\documentclass[final,5p,times]{elsarticle}

\usepackage{microtype}
\usepackage{dblfloatfix} % improves placement of two-column floats
\usepackage{placeins}    % provides \FloatBarrier

\usepackage[switch,mathlines]{lineno}

\usepackage{graphicx}
\usepackage{booktabs}
\usepackage{subcaption}
\usepackage{xurl}
\usepackage{longtable} % used for Supplementary Table S1 (one-column)
\usepackage{array}
\usepackage{tabularx}

\usepackage{enumitem}

\usepackage{amsmath}
\usepackage{amssymb}

\usepackage[T1]{fontenc}
\usepackage[utf8]{inputenc}

\usepackage[hidelinks]{hyperref}

\newcommand{\CJ}{CJ}
\newcommand{\NonCJ}{non-\CJ}
\newcommand{\SAM}{SAM2}
\newcommand{\AL}{active learning}
\newcommand{\xgb}{XGBoost}
\newcommand{\yolo}{YOLO}
\journal{Computers and Electronics in Agriculture}

\begin{document}

\begin{frontmatter}

\title{Human-in-the-loop instance dataset curation for sticky-trap pest imagery using segmentation proposals and active learning}

\author[inst1]{Hasan Jahanifar\corref{cor1}}
\ead{hjahanifar@uga.edu}

\author[inst1]{Hasan Mirzakhaninafchi}
\ead{hasan.mirzakhaninafchi@uga.edu}

\author[inst2]{Wesley M. Porter}
\ead{wporter@uga.edu}

\author[inst1]{Denis O. Kiobia}
\ead{denis.kiobia@uga.edu}

\author[inst1,inst3]{Glen C. Rains}
\ead{grains@uga.edu}

\cortext[cor1]{Corresponding author}

\address[inst1]{College of Engineering, University of Georgia, Tifton, GA 31793, USA}
\address[inst2]{Department of Crop and Soil Sciences, University of Georgia, Tifton, GA 31793, USA}
\address[inst3]{Department of Entomology, University of Georgia, Tifton, GA 31793, USA}

\begin{abstract}
Preparing instance-mask datasets from dense sticky-trap images requires both reliable object boundaries and consistent class decisions. We present a candidate-first, human-in-the-loop workflow that connects SAM2 mask proposals, handcrafted and ResNet-derived features, XGBoost scores, and recorded review decisions. The case study concerns cotton jassid (\emph{Amrasca biguttula}) on one yellow-card type photographed in two nearby cotton fields during one imaging campaign. In a retrospective audit of 10,097 labelled candidates from ten cards, the r92 checkpoint achieved average precision (AP) of 0.974 and precision, recall, and F1 of 0.901, 0.966, and 0.932 at a score threshold of 0.50. These values describe classification within the archived proposal and feature pool, not independent model selection. A five-card diagnostic audit separated proposal coverage of 737/740 insects from final point coverage of 622/740. On a non-independent three-card subset containing 416 reference polygons, automated output before corrective review achieved instance precision, recall, and F1 of 0.862, 0.825, and 0.843. Mean intersection over union (IoU) and Dice were 0.747 and 0.852 across 343 matched pairs. A controlled classifier ablation showed the largest engineered-feature AP loss after colour removal, but no clear benefit from adding deep features to the manual-feature subset. In an unmatched, single-annotator pilot, log-based time estimates were 74.0--90.3\% lower for candidate review than for bounding-box job activity; equivalent final quality and total cost were not established. A separate fixed-pool simulation favoured uncertainty sampling at the tabulated 200--2,000-label budgets, which exclude upstream supervision already represented in the input. The study provides a traceable curation workflow and separate measures of quality and effort, rather than a new detector architecture or evidence of prospective annotation performance or cross-domain transfer.
\end{abstract}

\begin{keyword}
instance segmentation; dataset curation; sticky traps; pest monitoring; human-in-the-loop; active learning; cotton jassid
%instance segmentation; dataset curation; sticky traps; pest monitoring; human-in-the-loop; active learning; XGBoost; SAM2
\end{keyword}

\end{frontmatter}

\renewcommand{\linelabel}[1]{}

% Sections (each file should contain its own \section{...})
\section{Introduction}

\linelabel{revloc:10:start}Agricultural computer vision depends on labelled examples that connect field observations with the objects a model must recognise. For automated sticky-trap reading, preparing and maintaining those examples is therefore part of the engineering task. An instance-level dataset requires decisions about object boundaries, class labels, and annotation consistency, together with a record of how those decisions were made \cite{Lin2014COCO,Cordts2016Cityscapes}. Dense sticky-card images make this task particularly demanding: small target insects must be distinguished from non-target organisms, debris, and card artefacts. Here, we examine the workflow used to prepare those data and the evidence needed to assess its outputs.\linelabel{revloc:10:end}

The practical challenge is to bring proposed boundaries, class decisions, and human corrections into one traceable process. A candidate-first workflow begins with proposed instances that a person can inspect, rather than requiring a new boundary to be drawn for every class decision. This separates three tasks: proposing geometry, assigning a target-class score, and accepting or correcting a label. Each task requires its own quality assessment. The design supports inspection and later dataset updates, while its effects on annotation effort and final-label quality must be measured under clearly defined tasks.

Active learning (AL) prioritises which candidates to review next. An operational AL cycle scores an unlabelled pool, selects potentially informative candidates, obtains human labels, and retrains the model \cite{settles2009al}. Although selection is often described at image level, candidate-level selection is useful in dense scenes because one image can contain many objects of different difficulty. The proposed instance becomes the unit to which a review budget is assigned. Selecting uncertain candidates directs attention to ambiguous decisions, but a budget measured in candidate labels does not by itself establish a reduction in human time.

Foundation segmentation models offer a complementary way to separate boundary generation from class assignment. The Segment Anything Model (SAM) introduced promptable segmentation across diverse imagery \cite{kirillov2023sam}. Its application to agricultural image segmentation has also been evaluated \cite{carraro2023samag}. SAM 2 extends this approach to images and videos, using streaming memory for real-time video processing and reporting improved accuracy and speed over SAM \cite{ravi2024sam2}. In agricultural annotation, proposed boundaries can be reviewed separately from class decisions that depend on the crop, pest, and acquisition setting. However, high-recall segmentation also produces masks for background artefacts and other non-target objects. A downstream classification and review process is therefore needed before those proposals can become training labels.

We examine this problem using yellow sticky-card photographs from the reported cotton-jassid campaign. The images contain small targets, non-target arthropods, adhesive reflections, debris, and printed or handwritten markings. These features of the images motivate a workflow that preserves both the proposed geometry and the basis for each class decision. Their individual effects on annotation time and error frequency were not measured.

The intended application is the preparation and maintenance of training data for automated trap readers. Previous studies have used classical image processing and handcrafted descriptors \cite{SolisSanchez2011,Espinoza2016}, as well as deep learning for insect detection and counting \cite{DingTaylor2016,Shen2018,li2021field,Proenca2022,Proenca2025}, including You Only Look Once (YOLO) architectures \cite{Redmon2016YOLO,domingues2022sticky,fotouhi2024persistent}. These systems continue to depend on suitable labelled data \cite{teixeira2023review}. A future maintenance cycle could add cards acquired under new conditions, review uncertain or disputed instances, trace labels to their source images, and prepare an updated training export. The retrained trap reader would then require independent evaluation. Our study addresses the curation records needed for that cycle; it does not test acquisition-drift detection, performance after dataset refresh, or improved integrated pest management (IPM) decisions.

\linelabel{revloc:42:start}Unmanned aerial vehicle (UAV) imagery supports related monitoring tasks at plant, canopy, and field scales. Studies have classified soybean pests in UAV images \cite{Tetila2020UAV}, mapped armyworm damage in summer maize \cite{Tao2022UAV}, detected soybean-aphid-induced canopy stress \cite{Marston2020UAV}, and recognised \emph{Halyomorpha halys} in drone-acquired images \cite{Giannetti2024UAV}. These applications include both direct pest observations and indirect crop responses. Our workflow instead starts with close-range photographs of insects captured on sticky cards and addresses instance-mask preparation, confounder rejection, and review traceability. The UAV studies provide useful application context, but their sensing modalities and evaluation tasks do not provide matched performance benchmarks for this workflow.\linelabel{revloc:42:end}

\linelabel{revloc:18:start}The learning component acts as a candidate-level quality-control classifier rather than a standalone detector. SAM2 proposes masks, which are represented by handcrafted geometry, Lab-colour and texture descriptors, together with features from masked crops processed by an ImageNet-pretrained backbone \cite{He2016ResNet}. Prototype similarity and principal component analysis (PCA) provide compact embedding-derived cues. XGBoost combines these predictors and supports instance weighting \cite{chen2016xgboost}. Deterministic identifiers connect candidates to source images, while review logs retain label decisions and the associated policy settings. The recovered card-grouped configuration supports this bookkeeping, although the limits of the historical training records remain important.\linelabel{revloc:18:end}

\linelabel{jr11:contribution:start}The contribution is a practical curation workflow with separately evaluated stages. Source-image and candidate identifiers connect masks, feature rows, scores, review decisions, and training exports. The case study assesses candidate discrimination on ten cards, point coverage on five cards, and automated instance-mask quality on a 416-insect polygon subset. A controlled classifier ablation, an unmatched three-card effort pilot, and a fixed-pool acquisition simulation examine additional aspects of the workflow. The component algorithms are established. We therefore focus on their documented integration and measured outputs, while retaining the limits imposed by the acquisition setting, retrospective checkpoint selection, incomplete preprocessing records, and the separate effort and simulation protocols.\linelabel{jr11:contribution:end}

\section{Materials and methods}

\subsection{Study system, crop and target pest}

\label{sec:study_system}

\linelabel{revloc:01:start}The study was carried out in two cotton fields in the Tifton area (Tift County), Georgia, USA, including (i) Horticulture Hill Research Farm at the University of Georgia (UGA), Tifton Campus (31.47$^\circ$N, 83.53$^\circ$W) and (ii) 4D Farm (North Pivot farm; 31.48$^\circ$N, 83.54$^\circ$W), during September--October 2025. Yellow sticky cards were used as part of the routine monitoring programme. Field management followed standard local production practices; no experimental pesticide treatments were imposed for this study beyond routine grower/field operations. Sticky cards were deployed on stakes at approximately canopy height; cards were spaced to support routine scouting coverage (deployment density and spacing were consistent within each field).\linelabel{revloc:01:end}

\linelabel{jr12:imaging_campaign:start}According to the first author's retained account, each physical sticky card was photographed once. Different cards were photographed on 18 days between 8 September and 1 October 2025. We used a binary label scheme for cotton jassid (CJ) and non-CJ objects. The non-CJ category included other arthropods, plant debris, dust, glue artefacts, and handwritten markings. This scheme served the objective of preparing CJ masks; it was not intended as a complete taxonomy for trap reading. The cards measured 3 $\times$ 5 in (7.6 $\times$ 12.7 cm) and carried a pre-printed black dashed grid. The reported dates describe the imaging campaign, not a common exposure period for all cards. A detailed calendar of deployment, replacement, and collection was not recovered.\linelabel{jr12:imaging_campaign:end}

\subsection{Image acquisition and initial labelling}
\label{sec:acquisition}
\begin{figure}[!htbp]
\centering
\includegraphics[width=\columnwidth]{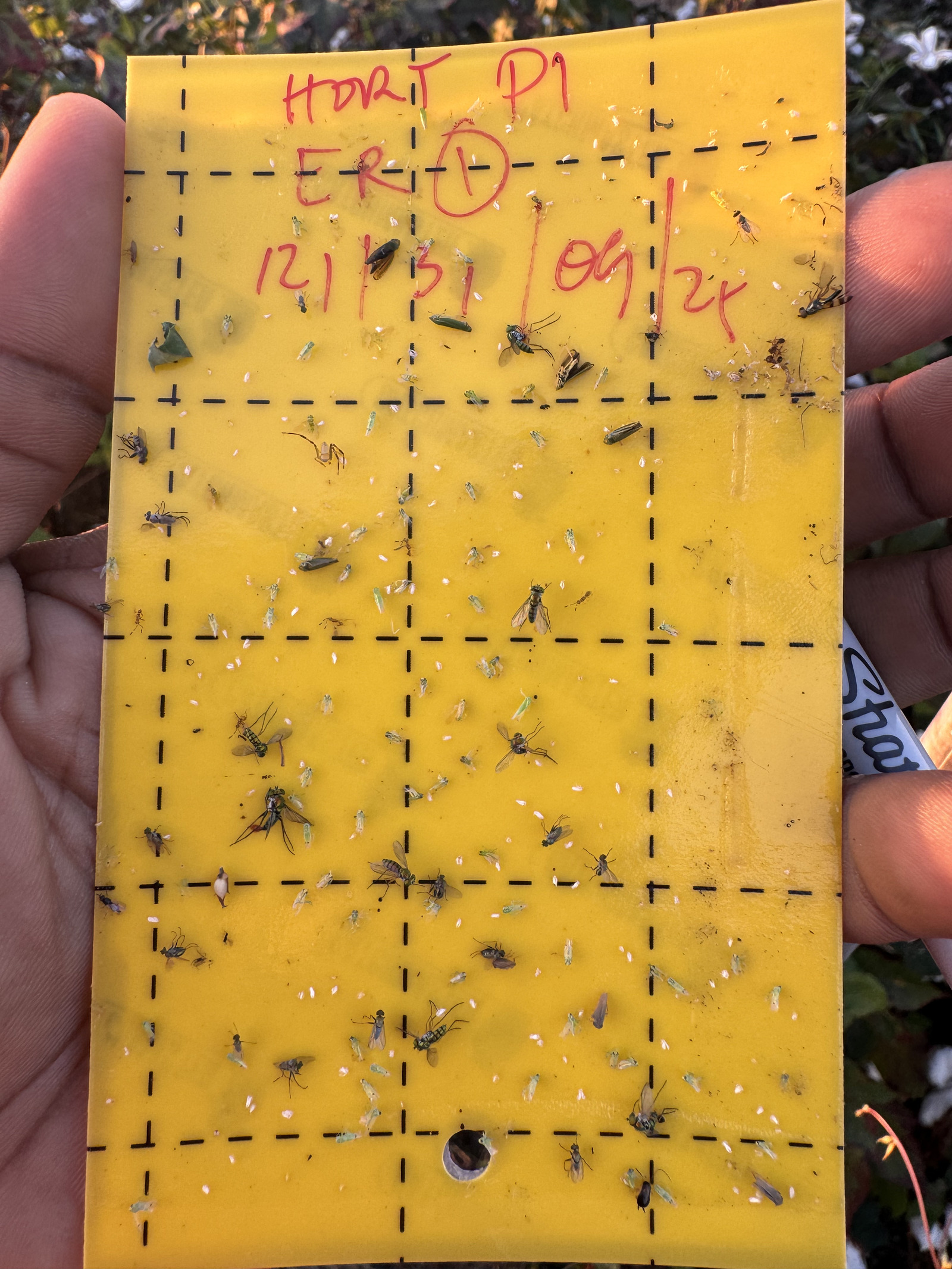}
\caption{Example of field image acquisition for a yellow sticky card.}
\label{fig:acquisition}
\end{figure}

During the imaging visits, cards were photographed in the field while held by hand under natural illumination (Fig.~\ref{fig:acquisition}) using an iPhone 15 Pro Max. Photographs were taken at approximately arm's length with the card centred in the frame, aiming to capture the full card with minimal motion blur. No flash or auxiliary lighting was used; images therefore reflect natural variation in illumination and background during imaging. Images were stored as JPEG files at the camera's native resolution (4032$\times$3024~px; 12~MP). A single full-card image (IMG\_9316; $n=1$ card) was manually annotated in Common Objects in Context (COCO) format, comprising 64 annotated instances in total (37 \CJ{} and 27 \NonCJ{}). These initial annotations were used to seed early model development and to establish the initial \CJ/\NonCJ\ annotation scheme; the separate point-audit cards used for end-to-end evaluation were annotated at point level. Annotations were produced in the Computer Vision Annotation Tool (CVAT) and spot-checked by the project lead for consistency of \CJ/\NonCJ\ assignment and polygon placement; disagreements were resolved by consensus. Each insect instance was assigned to one of two categories (\CJ\ /\ \NonCJ) and annotated primarily with polygon segmentations.

\paragraph{Scope of the evaluated acquisition setting}
\linelabel{revloc:44:start}The evidence concerns one target pest, one described yellow-card type, two nearby cotton fields, one September--October 2025 campaign, and one reported handheld camera protocol. Each full-card image represents a different physical card under that account. This avoids repeated photographs of the same card within the reported collection, but does not establish independence among trap locations or verify the historical training splits and preprocessing. Variation within the campaign is not a cross-domain validation design. We did not separately evaluate other pests, crops, regions, seasons, trap types, cameras, or lighting regimes.\linelabel{revloc:44:end}

\subsection{Pipeline overview}

\label{sec:pipeline_overview}

\linelabel{revloc:16:start}\paragraph{Agricultural design rationale}
The workflow separates proposed geometry, target-class decisions, and human review. This allows a questionable dataset entry to be examined at the appropriate stage: an insect may lack a proposal, a proposed mask may be fragmented, or a class decision may require correction. Source-image and candidate identifiers connect these records. The design is intended to support dataset updates and maintenance of downstream trap readers, although its effects on model performance, total cost, and field decisions were not tested.\linelabel{revloc:16:end}

Figure 2 shows how full-card photographs become reviewed instance records. Images are optionally normalised and then tiled. SAM2 proposes candidate masks, and feature extraction represents each mask and its image region using handcrafted and embedding-derived descriptors. XGBoost assigns a target-class score to each candidate. Human decisions are then joined to the corresponding candidate identifiers and used in the review-and-retrain cycle.

\linelabel{jr11:dataflow:start}The unit of review is an individual candidate mask, not a complete image. In Figure 2, ``Extract features'' produces the rows used by the training and inference stages. ``Attach reviewed labels'' adds the target/non-target decision and review tag. Training fits the tabular classifier; inference scores an existing mask rather than generating a new boundary. ``Monitoring \& Feedback'' represents the implemented review and retraining cycle. The fixed-pool AL experiment in Section 2.10 evaluates a separate acquisition simulation, not the complete prospective cycle.\linelabel{jr11:dataflow:end}

\begin{figure*}[t]
\centering
\includegraphics[width=0.85\textwidth]{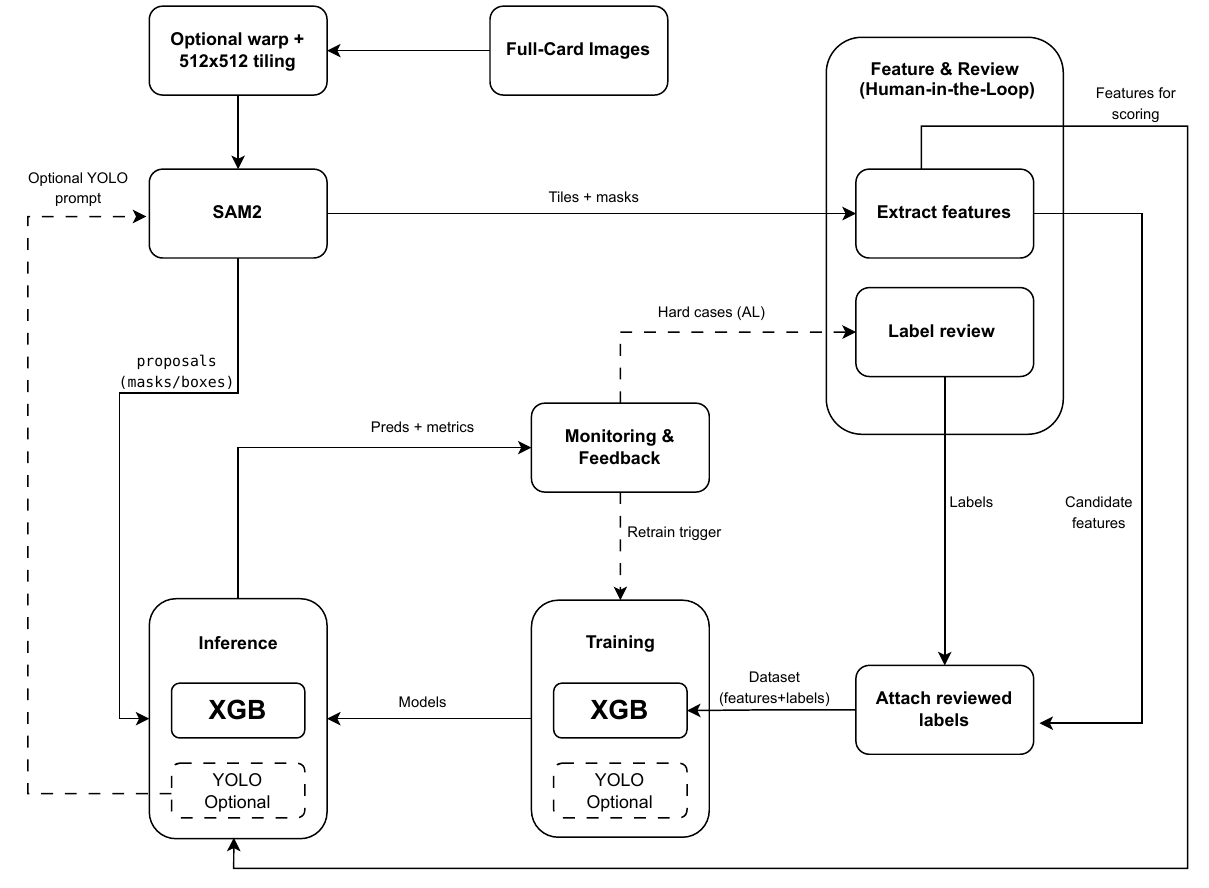}
\caption{Data flow through the candidate-first workflow. Tiled images and proposed masks enter feature extraction; reviewed labels are attached to candidate rows to form the classifier-training table. The trained classifier scores candidates, and monitoring returns difficult cases for review and possible retraining. Dashed \yolo{} blocks represent configurable prompting, training and inference support, not a reported comparative ablation. The scientific audits use \xgb{} scores on saved candidates; this does not establish that historical proposals came only from the automatic mask generator (AMG) (Section~\ref{sec:sam2}).}
\label{fig:pipeline_overview}
\end{figure*}

\subsection{Tiling, dataset bookkeeping, and card-level split provenance}
\label{sec:tiling}
\linelabel{revloc:33:start}To increase sensitivity to small insects and to support rapid iterative review, each full-card image was partitioned into square tiles using a deterministic fixed-grid procedure. In all experiments reported here, tiles were $512\times512$ px with a stride of 512 px for the main grid. A non-overlapping stride was chosen to reduce computation and simplify bookkeeping during iterative review. This choice can increase boundary fragments when insects lie near tile edges; we therefore log border-touching candidates explicitly and address duplicates downstream via per-image non-maximum suppression (NMS) during end-to-end evaluation (Sec.~\ref{sec:e2e_eval}). To ensure full spatial coverage, the last tile along each axis was aligned to the far image boundary when the stride did not land exactly (which can introduce slight overlap for boundary tiles). Whenever a tile crop was smaller than $512\times512$ (e.g., if an input image was smaller than one tile), we placed the crop on a $512\times512$ canvas and filled the remaining area using a constant edge-value fill equal to the crop's bottom-right pixel (\texttt{pad=edge} in the provided tiling script).\linelabel{revloc:33:end}

Tiles were named deterministically as:
\begin{center}
\texttt{<base>\_y<yyyyy>x<xxxxx>.jpg},
\end{center}
where $y$ and $x$ denote the upper-left pixel coordinates in the original image and are stored as zero-padded integers (e.g., \texttt{IMG\_9510\_y01024x00512.jpg}). This convention enables unambiguous reconstruction of neighbourhood context (e.g., adjacent tiles in a $3\times3$ montage) and consistent tracking of candidates across \AL\ rounds and review sessions.

The original card was the intended splitting unit. Tiles from one card were assigned together, and the recovered training configuration used card identity as its grouping variable. The available records allow us to identify several data populations, but not to reconstruct every historical training decision.

\linelabel{revloc:45:start}Earlier bookkeeping reported 129 source cards. We did not recover an authoritative inventory supporting that count. The source COCO registry contains 128 image records, while an associated 127-ID list excludes only IMG\_9326 and matches the card identities in the later feature table. The registry contains 64 seed annotations, all on IMG\_9316. Its other 127 image records have no annotations in that file, including 126 retained in the ID list. These records establish the 128-to-127 difference, but do not explain why IMG\_9326 was excluded. Table S6 separates these findings from the unconfirmed count of 129.\linelabel{revloc:45:end}

\linelabel{jr03:populations:start}The recovered historical snapshot contains 363,563 feature rows from 84 cards. Those rows are unchanged in a later table containing 511,082 rows from 127 cards; the later table adds 43 cards and 147,519 rows. All 56,843 saved r92 internal-test records from 18 cards match the historical snapshot by tile, annotation, scale, and available label, review, and box metadata. The retained model also reproduces their probabilities. The 18 cards contribute 72,539 snapshot rows, leaving 291,024 rows from 66 cards. This 66-card complement was reconstructed during revision and is not an original fit manifest. File timestamps support the sequence of events, but do not identify the exact training inputs, inner folds, or preprocessing state used for each row.\linelabel{jr03:populations:end}

The recovered 84-card snapshot, later 127-card table, and saved 18-card internal-test set share no card identities with the ten-card candidate audit, five-card point audit, or three-card polygon subset. This supports separation of the represented cards. It does not, however, verify the exact data consumed during the original fit. We therefore describe the ten fully reviewed cards as a retrospective candidate audit rather than an independent model-selection test.

\linelabel{jr03:selection:start}Checkpoint selection must also be distinguished from card separation. An earlier saved analysis ranked 134 archived models by AP on 10,097 labelled audit candidates and selected r92. Table 5 reports a separate ten-checkpoint rescoring performed during revision. We found no record showing that r92 had been selected using training data alone before the audit was inspected. Its reported performance may therefore be optimistic for checkpoint-independent generalisation. Freezing the separately fitted ablation models before evaluation controls that revision run; it does not make the reused audit previously unseen or establish the original r92 selection history.\linelabel{jr03:selection:end}

\paragraph{Checkpoint input completeness}
The r74, r76, and r82 rows remain diagnostic because each model requires 13 \texttt{gv\_\textasteriskcentered{}} inputs absent from the audit table. The recorded scorer passed these columns as NaN to the archived pipelines rather than using its zero-fill fallback. Comparisons requiring all expected input columns therefore use r53, r73, r92, r106, r110, r112, and r121. This restriction establishes column availability, not matched historical training or preprocessing. A recovered GV training export contains 346,278 rows from 77 cards, none in the ten-card audit, but cannot provide the missing candidate-specific audit values. The inspected laptop CSV files also contained no aligned replacement values. Historical mixed-input summaries are consequently retained as diagnostics rather than strict feature-complete rankings.

The point audit contains IMG\_9459, IMG\_9460, and IMG\_9486, which are outside the candidate audit, together with overlapping cards IMG\_9406 and IMG\_9487. The polygon subset contains IMG\_9459, IMG\_9486, and IMG\_9487; the last also appears in the candidate audit. These are diagnostic revision subsets, not independent estimates of model-selection generalisation. The effort pilot uses the same three card identities as the polygon subset, but measures separate tasks and records.

\subsection{Card normalisation, dashed-grid localisation, and background colour reference}
\label{sec:card_norm}
Because cards were photographed by hand under variable backgrounds and viewpoints, each full-card image was optionally normalised to a canonical, fronto-parallel geometry. The yellow card region was segmented in hue, saturation and value (HSV) colour space and the largest connected component was selected. When its boundary could be reliably approximated by a quadrilateral, a four-point perspective transform was applied to warp the card into a rectangle; otherwise, the identity warp was used and subsequent steps operated in the original image geometry. \emph{HSV was used only for this geometric localisation/warping step and was not used to compute candidate-level colour features in the reported experiments.}

To provide a stable spatial reference, the pre-printed dashed grid was localised on the warped card using a spacing-constrained peak-search method designed to be robust to dashed lines and clutter. Grid localisation supports scale-robust spatial features (cell indices) and enables consistent visualisation and quality assurance (QA) across cards with variable pose. Briefly, we computed a ``darkness'' map (Gaussian-blurred greyscale background minus greyscale intensity), applied a percentile-based threshold to obtain an ``ink'' mask, then formed one-dimensional (1D) row and column projections that were smoothed with a Gaussian filter. Candidate line positions were obtained by peak picking and selecting the set of peaks that best matched the expected dashed-grid spacing under tolerance constraints. Robustness was improved by sweeping threshold percentiles and border-masking fractions and selecting the best-scoring configuration.

Finally, a robust reference colour for the card background was estimated to support background-relative colour features and masked-crop embedding extraction. Background statistics were computed in the Commission Internationale de l'\'Eclairage (CIE) Lab colour space by sampling pixels from a border band (width $\approx 5\%$ of the smaller image dimension). The median $a^\ast$ and $b^\ast$ values were used as background references, and a small corner patch provided a representative blue--green--red (BGR) background colour for background replacement during masked crop creation.

\subsection{Candidate proposals using \SAM}

\label{sec:sam2}

\linelabel{revloc:19:start}SAM2 generates candidate masks for each tile under a configurable policy. \texttt{auto} uses the automatic mask generator (AMG), \texttt{prompt} uses externally prompted masks, and \texttt{both} combines the two. The recovered \texttt{xgb\_recall} launcher supports \texttt{both}. Saved point-audit outputs contain YOLO-support fields, and a prompt-only visualisation for IMG\_9459 contains masks that match saved candidate identifiers. These records rule out a blanket claim that all historical proposals were AMG-only or that no YOLO weights were loaded. The exact source and launch settings of every audited proposal remain unverified.\linelabel{revloc:19:end}

\linelabel{jr11:boxprompts:start}In the optional prompting route, YOLO detections provide boxes to the SAM2 image predictor. The recovered code pads each box using \texttt{yolo\_pad\_frac=0.02}, requests multiple masks, and retains the highest-scoring result. Under \texttt{both}, these masks are combined with AMG proposals before feature extraction. This describes an implemented route; it is not evidence from a controlled test that YOLO prompting improves recall.\linelabel{jr11:boxprompts:end}

\linelabel{jr11:amg:start}AMG first computes an image representation for a tile and then evaluates a regular grid of foreground-point prompts. With 64 points per side, it evaluates 4,096 prompts in batches of 512. The predictor returns masks and predicted mask-quality scores. The generator applies quality and stability criteria and within-crop bounding-box NMS. Stability compares masks obtained at two logit thresholds. In the documented recall configuration, predicted IoU must exceed 0.80 and stability must be at least 0.88. No additional crop layers are generated when \texttt{crop\_n\_layers=0}. These prompts require neither human clicks nor target-class labels; class assignment follows through the classifier and reviewer.\linelabel{jr11:amg:end}

The pipeline also supports multiscale AMG through \path{ms_scales} and IoU-based merging. Candidates from different tiles are retained for review, and evaluation handles duplicates after mapping them to full-image coordinates. The documented launcher defaults to \path{ms_scales=\{1.0\}}, but this default does not verify the settings used in every historical card run.

% \begin{table}[t]
% \centering
% \small
% \setlength{\tabcolsep}{6pt}
% \renewcommand{\arraystretch}{1.05}
% \begin{tabular}{@{}p{0.62\linewidth} p{0.28\linewidth}@{}}
% \toprule
% \textbf{AMG parameter} & \textbf{Value} \\
% \midrule
% \texttt{points\_per\_side} & 64 \\
% \texttt{points\_per\_batch} & 512 \\
% \texttt{pred\_iou} & 0.80 \\
% \texttt{stability} & 0.88 \\
% \texttt{crop\_n\_layers} & 0 \\
% \texttt{crop\_n\_points\_downscale\_factor} & 2 \\
% \texttt{crop\_overlap\_ratio} & 0.40 \\
% \texttt{exclude\_largest} & \texttt{false} \\
% \bottomrule
% \end{tabular}
% \end{table}

\subsection{Candidate-level feature extraction and diagnostic gate indicators}

\label{sec:features}

\linelabel{revloc:14:start}The recovered feature export combines handcrafted mask descriptors with pretrained visual features. The retained r92 model uses 93 ordered predictors and a fitted median imputer. Exported fields, model inputs, and operational diagnostics must be distinguished: the model excludes the constant training-export SAM-confidence fields and reserved Hu/topology fields. Table S8 summarises the differences between the recovered training representation and the saved audit representation.\linelabel{revloc:14:end}

\linelabel{jr02:geometry:start}\paragraph{Mask geometry and spatial context}
Let $\Omega$ denote foreground mask pixels and $A_c$ the area enclosed by the largest external contour. The recovered helper uses $A_c$, rather than $|\Omega|$, in normalised area and related ratios: extent $A_c/(wh)$, solidity relative to the contour's convex hull, and circularity $4\pi A_c/P^2$, with the implementation's numerical stabilisers. It also records contour perimeter $P$, bounding dimensions, centroid, elongation, and eccentricity. The integer-truncated \texttt{area\_px} export is not an r92 predictor.\linelabel{jr02:geometry:end}

Spatial encoding differs between stages. The training exporter divides centroid coordinates by the resized tile dimensions and assigns them to a 3 $\times$ 3 layout. The audit stores discrete grid indices whose normalised values equal row/4 and column/2 and can exceed one. Rescoring preserves these saved values rather than converting one encoding into the other. The separate \texttt{touching\_border} predictor is populated in both tables.

\paragraph{Background reference}
Candidate colour and illumination descriptors use Lab values relative to a local background estimate. The recovered training exporter estimates background chroma from the border of each resized tile; the operational helper uses its own local input image. A single background reference is therefore not necessarily shared across a complete card. In the chroma equations below, $(\cdot)_\Omega$ denotes the mean over mask pixels, and $R$ is the surrounding ring formed by dilating the mask with a radius of 5 pixels. We also recorded within-mask means, medians and standard deviations of $L^*$, $a^*$ and $b^*$; the 20th, 40th, 60th and 80th percentiles of $b^*$; and a coarse $2\times2$ quadrant occupancy in the $(a^*,b^*)$ plane relative to the mask medians.

\linelabel{jr02:gates:start}\paragraph{Gate-style scores}
The training table contains seven continuous gate-style scores and one binary border indicator. Light, colour, shape, and robustness scores combine numerical descriptors. \texttt{g\_embed} repeats \texttt{embed\_sim}, and \texttt{g\_quality} averages component scores. The field \texttt{g\_maha} is $1-d/(d+5)$, where $d$ is the Euclidean norm of the 32 PCA coordinates; it is not a covariance-based Mahalanobis test. These scores also differ from the Boolean diagnostics recorded by the operational workflow.\linelabel{jr02:gates:end}

All eight gate columns are present but empty in the exact 10,097-row audit input. The r92 imputer replaces them with its fitted medians, leaving eight constant gate inputs and 85 populated predictors. The audit therefore does not measure the contribution of candidate-varying gate scores or establish a common feature generator across training and evaluation. Score reproduction preserves the saved values and fitted imputation; it does not recompute the gates or replace them with zero.

\paragraph{Texture and reserved fields}
The texture descriptors comprise Sobel-gradient summaries, the legacy masked-region statistic \texttt{LBP\_u5}, and gradient-based contrast and homogeneity proxies. \texttt{LBP\_u5} is retained as implemented rather than described as a standard uniform-LBP histogram. The code retains the names \texttt{GLCM\_contrast} and \texttt{GLCM\_homogeneity} for compatibility, although these fields are not calculated from a full grey-level co-occurrence matrix.

The recovered exports assign constant values to the reserved Hu and topology fields: Hu slots are zero, and the topology defaults are 1/0. The r92 predictor list excludes them. It also excludes the training-export \texttt{pred\_iou} and \texttt{stability} fields, which are fixed at one. Varying confidence values in other operational records do not change that model-input list.

\paragraph{Deep embeddings and PCA}
In the recovered training exporter, images and masks are resized at scales 0.67, 0.80, 1.00, and 1.25 before feature and masked-crop extraction. Image interpolation is linear and mask interpolation is nearest-neighbour. The separate prototype/PCA recipe instead crops first and resizes patches at 0.85, 1.00, and 1.15. A tight bounding region was expanded using \texttt{PAD\_FRAC=0.10}. Pixels outside the mask were replaced with a representative card-background colour. The crop was converted to RGB, resized and centre-cropped to $224\times224$, and normalised using ImageNet channel statistics. An ImageNet-pretrained ResNet-50, with its final classification layer replaced by an identity mapping, provided the penultimate representation, which was L2-normalised.

The prototype recipe averages L2-normalised embeddings from a positive reference collection and normalises the resulting mean. The training exporter stores

\[
e_{\mathrm{export}}=\operatorname{clip}\!\left((z^\top\mu+1)/2,0,1\right)
\]

as \texttt{embed\_sim}. This is a rescaled cosine, not the raw cosine. The audit retains its archived scalar without conversion. Its per-row raw embeddings and producer-state record are unavailable, so we cannot verify that training and audit use the same similarity convention.

\linelabel{jr02:similarity:start}In \texttt{ultra} mode, a saved mean and component matrix produce 32 PCA coordinates. The producer can update its state, and the historical rows are not fully linked to particular transforms. We therefore cannot establish that one transform generated every training and audit row. Holding an exported table fixed during revision does not resolve that historical question.\linelabel{jr02:similarity:end}

Recovered raw arrays reproduce the saved PCA centring mean and prototype vector (Table S7). Associated membership records identify 17 cards, six of which also occur in the saved r92 internal-test set; none occurs in the ten-card candidate audit. These findings recover part of the history, but not the component fit, individual vector identities, or transform state used for r92's feature rows. They establish neither training-only preprocessing nor an effective leakage contribution. A complete raw matrix aligned with the four-scale classifier rows remains unavailable.

\paragraph{Background-referenced colour differences}

\[
\Delta a^\ast = a^\ast_{\mathrm{bg}} - \overline{a^\ast}_{\Omega}, \qquad
\Delta b^\ast = \overline{b^\ast}_{\Omega} - b^\ast_{\mathrm{bg}}
\]

\[
\begin{aligned}
\Delta a^\ast_{\mathrm{med}} &= \mathrm{med}(a^\ast|\Omega)-\mathrm{med}(a^\ast|R),\\
\Delta b^\ast_{\mathrm{med}} &= \mathrm{med}(b^\ast|\Omega)-\mathrm{med}(b^\ast|R).
\end{aligned}
\]

\subsection{Tabular classifier training and review-aware weighting}

\label{sec:ablation_methods}

\linelabel{revloc:15:start}\linelabel{jr11:boosting:start}XGBoost classifies each candidate as CJ or non-CJ from the combined handcrafted, gate-style, and embedding/PCA predictors. Each feature row supplies the predictors, and its reviewed class supplies the target. Successive trees minimise a weighted binary-logistic objective. A sample weight changes that row's contribution to fitting; it does not change the label or mask.\linelabel{jr11:boosting:end}\linelabel{revloc:15:end}

\linelabel{jr11:weights:start}Review tags contribute multiplicative factors of 1.0 for \texttt{accept/flip}, 0.4 for \texttt{sus\_accept/sus\_flip}, and 0.0 for \texttt{skip}, which is excluded. The factor 0.4 is a heuristic reduction for an uncertain judgement, not a calibrated probability of correctness. These tag factors are not necessarily the complete training weights. The recovered trainer can first combine previous-round prediction, near-threshold, and border/tiny-negative factors. The r92 sidecars record the tag map and related settings, but not the exact final historical weight of every row. The controlled ablation uses its recorded weight vector, whereas the offline AL fit does not use action-derived weights. Audit weighting and weighted interaction counts use the tag map alone.\linelabel{jr11:weights:end}

\linelabel{jr11:training:start}The trainer includes an optional search branch targeting five GroupKFold splits and 30 sampled parameter settings. Its availability does not show that r92 ran a new search. The r92 sidecars record \texttt{param\_source=prev\_best}, 93 inputs, XGBoost 2.1.1, and 796 selected trees; its parameter file is byte-identical to those of r86--r91. Recorded settings include \texttt{scale\_pos\_weight=1.0}, review-aware weighting, optional Safe-SMOTE with ratio 0.5 and three neighbours, and early stopping after 30 rounds with an intended group-based validation fraction of 0.30. The source fits median imputation and applies feasible Safe-SMOTE within the relevant training branch. The sidecars do not establish the branch executed, original inner partitions, or complete resampling realisation. Fitting uses \texttt{aucpr}; reported audit AP uses \texttt{sklearn.metrics.average\_precision\_score}.\linelabel{jr11:training:end}

\linelabel{revloc:11:start}\paragraph{Controlled ablation}
We evaluated classifier sensitivity using the frozen 363,563-row historical feature table, locked training and validation populations of 291,024 and 56,843 rows, and one prespecified resampling realisation. The nine evaluated configurations comprise a newly fitted 93-feature Full reference and eight contrasts: manual- and deep-feature subsets; removal of colour, shape, texture, or embedding similarity; removal of training weights; and removal of Safe-SMOTE. All use the same split, seed 42, XGBoost 2.1.1 on CUDA, and early stopping on the locked validation population. The Full reference is not the archived r92 checkpoint.\linelabel{revloc:11:end}

\linelabel{jr05:design:start}A 93-dimensional median imputer was fitted on training rows. Shared Mixup--Dropout--Jitter preparation produced 1,309,608 rows, and a single full-space Safe-SMOTE realisation added 147,841 rows. Feature variants then selected their columns. The no-Safe-SMOTE variant uses the pre-SMOTE population; the no-weight variant replaces the weight vector with ones. Removing a feature family also removes composite predictors that depend on it. The manual subset retains 57 predictors and excludes explicit embedding/PCA inputs. The deep subset retains 32 PCA coordinates, \texttt{embed\_sim}, \texttt{g\_embed}, and \texttt{g\_maha}, for 35 predictors. Both exclude \texttt{g\_quality}. Because synthetic-neighbour selection used the full representation, these are retained-column contrasts, not independently prepared manual-only and deep-only pipelines.\linelabel{jr05:design:end}

\linelabel{jr05:audit:start}The ablation also uses its own fixed transformation of the audit table. It maps the stored similarity $s$ to $\operatorname{clip}((s+1)/2,0,1)$, reconstructs the eight gate scores, and recomputes centroid-based 3 $\times$ 3 grid coordinates at tile size 512. Every feature projection uses the same transformed table and fitted imputer. This preparation differs from the unchanged r92 rescoring. It does not establish that the archived similarity was raw cosine or that historical embeddings share a common producer state.\linelabel{jr05:audit:end}

The planned true no-PCA contrast could not be run because raw embeddings aligned with the locked four-scale classifier rows were unavailable. Later raw-array recovery did not establish that alignment. The separately labelled exploratory \texttt{no\_deep\_pca\_features} configuration removes the 32 PCA columns and their dependent \texttt{g\_maha} and \texttt{g\_quality} fields, leaving 59 predictors, including similarity and \texttt{g\_embed}. It is not a comparison with raw embeddings.

For this revision run, models were frozen before audit labels were read for evaluation. All configurations used the same previously inspected ten cards: 10,097 candidates, including 2,032 CJ positives. Those cards were not used within this run for fitting, imputation, early stopping, or threshold and variant selection. These controls do not make the audit independent or alter the historical selection of r92. AP is threshold-free; recall and F1 use 0.5. Variant-minus-Full differences use 10,000 paired card-cluster percentile bootstrap replicates, seed 2026081201, common card multiplicities, and no refitting. The 95\% intervals are descriptive, without multiplicity adjustment or p-values, and one fitted realisation does not measure training-seed variability.

\subsection{Classifier scoring and optional \yolo{} support}

\linelabel{revloc:20:start}The scientific comparisons use XGBoost probabilities on fixed feature rows. The point and polygon evaluators threshold and rank the saved \texttt{xgb\_p} column; they do not use the fused score or hybrid keep/reject decision. This establishes how the saved candidates were scored, not that their masks were generated without detector prompts.\linelabel{revloc:20:end}

YOLO has two optional implementation roles. Its boxes can prompt additional SAM2 masks, and matched YOLO/XGBoost probabilities can support a downstream hybrid decision. The code includes configurable fusion, disagreement overrides, and missing-support rules, documented in Table S1. No controlled performance comparison in this study varies that branch. Saved hybrid displays remain operational records rather than the decision rule for the scientific metrics. The separately scoped runtime profile includes ancillary YOLO prompting.

\linelabel{jr02:replay:start}\paragraph{Retained-model checks}
We checked the identities of the 84-card feature snapshot, ten-card audit table, and r92 model against their recorded files. Using the ordered schema and fitted imputer reproduced all 10,097 audit probabilities at float32 precision and preserved the reported results at 0.50. The corresponding snapshot rows also reproduced all 56,843 saved internal-test probabilities without refitting. These checks establish consistency between the model and saved tables. They do not reconstruct the original fit or demonstrate identical image-to-feature processing across training and audit.\linelabel{jr02:replay:end}

\subsection{Active learning and human-in-the-loop review}

\label{sec:al}

\label{sec:human_effort}

\paragraph{Operational selection}
The review interface defines a score $p^{ui}$ and an effective threshold $\tau_{\mathrm{eff}}$. The XGBoost-only policy uses $p_{\mathrm{xgb}}$ and $\tau_{\mathrm{xgb}}$. Under the hybrid policy, a valid YOLO match permits use of the fused score and $\tau_{\mathrm{det}}$; otherwise the interface falls back to the XGBoost score and threshold. The distance from the effective threshold is $d=|p^{\mathrm{ui}}-\tau_{\mathrm{eff}}|$, and the corresponding uncertainty score is $u=\max(0,1-\min(1,d/m))$, with $m=0.20$.

\linelabel{jr01:shortlist:start}The five archived operational runs used in the point audit each saved 50 candidates per card. Selection combined review-score uncertainty with XGBoost--YOLO disagreement. The logs record both options, and the saved reasons distinguish uncertainty, disagreement, and their overlap. The resulting lists are therefore not limited to candidates inside the uncertainty margin. This operational selection differs from the fixed-pool simulation below.\linelabel{jr01:shortlist:end}

\linelabel{revloc:46:start}\paragraph{Offline oracle comparison}
The uncertainty-versus-random experiment uses one fully reviewed table with fixed labels and features. The recovered notebook records 6,079 acquisition-pool rows and 4,018 internal-holdout rows from the 10,097-row table. The source groups rows by original-card roots and reuses one split across repeats, but the original row-membership manifest was not retained. Each run starts with 100 randomly selected candidates and adds batches of 50, up to 2,000 labels. Saved results cover ten repeats per strategy and 39 budget points.\linelabel{revloc:46:end}

\linelabel{jr11:al_seeds:start}At each step, a classifier is fitted to the selected labels and evaluated by AP on the fixed holdout. Random acquisition samples from the remaining pool; uncertainty acquisition selects the smallest $|p-0.5|$. Unlike operational review, the simulation neither queries a person nor applies action-derived weights in the fit call. The random arm uses a seed offset of 10,000 relative to the uncertainty arm, so their initial samples differ. Both 100-label points are scored before policy-specific acquisition. Their difference is therefore an initialisation difference, not an effect of uncertainty selection. Means and sample standard deviations describe repeats on the same data, not independent card collections or paired identical-start experiments.\linelabel{jr11:al_seeds:end}

\linelabel{jr10:contract:start}The recovered source selects numeric predictors after excluding labels, weights, identifiers, and explicitly named prediction fields, then zero-fills non-finite values and converts them to float32. Applied to the retained table, this rule selects 105 columns, including \texttt{uncertainty}, which equals $2\min(p_{\mathrm{stored}},1-p_{\mathrm{stored}})$ for saved \texttt{xgb\_proba}. This feature list was reconstructed from the code and data; it was not emitted by the historical run. The nominal budget thus counts selected labels within an already processed and scored table, rather than all upstream supervision. The source prefers XGBoost but allows a HistGradientBoosting fallback. The executed backend, overrides, and exact original split identifiers were not recorded.\linelabel{jr10:contract:end}

The experiment does not regenerate proposals or features, introduce distribution shift, simulate new reviewer errors, or measure annotation time. Existing labels serve as oracle truth without an independent assessment of their error or bias. The historical preprocessing limits therefore remain relevant. Later image-budget and detector-assisted application runs are separate from this experiment.

\linelabel{jr12:label_snapshot:start}\paragraph{Frozen review labels}
Candidate metrics use the frozen effective-label table. Three IMG\_9443 candidates retain earlier CJ labels even though their supplied event histories end with \texttt{skip}. The historical skip-resolution rule and snapshot cutoff remain unknown. We preserved the 10,097-row population and the raw histories rather than retrospectively imposing a new rule. Reproducing this table does not resolve that ambiguity.\linelabel{jr12:label_snapshot:end}

\linelabel{jr06:pilot:start}\paragraph{Human effort}
The pilot compares CJ-only bounding-box job activity in CVAT with review of both CJ and non-CJ candidates on three cards. The study identifies the first author as the annotator for both tasks, and he confirmed the candidate-label review. Selected review logs use an XGBoost-only policy at 0.40, distinct from the automated-mask audit at 0.50. Label confirmation does not establish exhaustive missed-insect search, boundary correction, duplicate removal, or independently verified final exports.\linelabel{jr06:pilot:end}

\linelabel{revloc:39:start}Let $t_i$ denote the timestamp of CVAT event $i$, and let $d_i$ be its duration in seconds for a \texttt{change:frame} event and zero otherwise. The inter-event gap is $g_i=t_i-(t_{i-1}+d_{i-1})$, with $\Delta_{\max}=100\,\mathrm{s}$. For the review stream, $\tau_k$ denotes the timestamp of retained manual action $k$ after the stated exclusions, and $\mathbb{I}[\cdot]$ denotes an indicator. Weighted interaction effort is recorded separately as $E=\sum_{k=1}^{K}w(a_k)$, where $a_k$ is the review action: accept/flip has weight 1.0, uncertain accept/flip 0.4, and skip 0. This quantity is not elapsed time. Both time estimates use a 100-s idle threshold, but the tasks and event streams differ. Positive gaps above 100 s are discarded, not capped at 100 s. The review-time calculation excludes \texttt{auto\_accept}, \texttt{bulk\_accept\_rest}, \texttt{bulk\_accept}, \texttt{accept\_rest}, and \texttt{as\_is}. A legacy heuristic additionally treats rows within a second containing at least ten events as automatic; that inferred count can overlap explicitly automatic rows. In the selected sessions, all 1,723, 1,252, and 1,346 excluded rows are explicitly \texttt{auto\_accept}. Disabling burst inference leaves their results unchanged. The heuristic affects the separately retained legacy IMG\_9486 session.\linelabel{revloc:39:end}

Review time covers qualifying gaps between retained manual actions. It excludes time before the first and after the last action and can include waiting within retained gaps. Proposal generation, feature extraction, scoring, and the human handling of bulk operations are not separately measured by this estimate. Action weights are also separate from time and independently assessed label correctness. These quantities do not provide the full human-plus-machine cost.

\linelabel{jr06:effort_replay:start}Independent reconstruction from the original logs reproduced manual job times of 968.589, 911.579, and 877.293 s and review times of 252, 197, and 85 s for IMG\_9459, IMG\_9486, and IMG\_9487. No selected-session gap exceeded 100 s, and no frame-change duration contributed. Manual estimates therefore span recorded job activity, including loading, saving, and export, rather than drawing alone. Review estimates span only the retained manual actions.\linelabel{jr06:effort_replay:end}

The selected IMG\_9486 summary corresponds to the 61-action, 197-s session. Another session contains the same 1,313 candidate keys but different timestamps and 15 different labels; its legacy burst rule gives 47 actions and 181 s. We retained the summary-linked session rather than substituting the shorter result. No prospective session-selection rule is established. Only within-file time differences were used because CVAT timestamps include offsets whereas review timestamps do not. Rectangle-creation events corroborate 140, 132, and 135 boxes, but final box geometry and session-bound reviewed-mask exports were not verified. The separately retained July reference polygons and preparation logs are not the February timed outputs and do not contribute to the pilot times.

\paragraph{Timing equations}

\[d = \lvert p_{\mathrm{ui}}-\tau_{\mathrm{eff}}\rvert\]

\[T_{\mathrm{manual}} = \sum_{i=2}^{N} \mathbb{I}[0 < g_i \le \Delta_{\max}]\, g_i + \sum_{i:\,\mathrm{scope}_i=\texttt{change:frame}} d_i\]

\[T_{\mathrm{review}} = \sum_{k=2}^{K} \mathbb{I}[0 < (\tau_k-\tau_{k-1}) \le \Delta_{\max}](\tau_k-\tau_{k-1})\]

\[\mathrm{Time\ ratio}=\frac{T_{\mathrm{manual}}}{T_{\mathrm{review}}},\qquad \mathrm{Reduction}=1-\frac{T_{\mathrm{review}}}{T_{\mathrm{manual}}}\]

\begin{figure*}[t]
\centering
\includegraphics[width=0.98\textwidth]{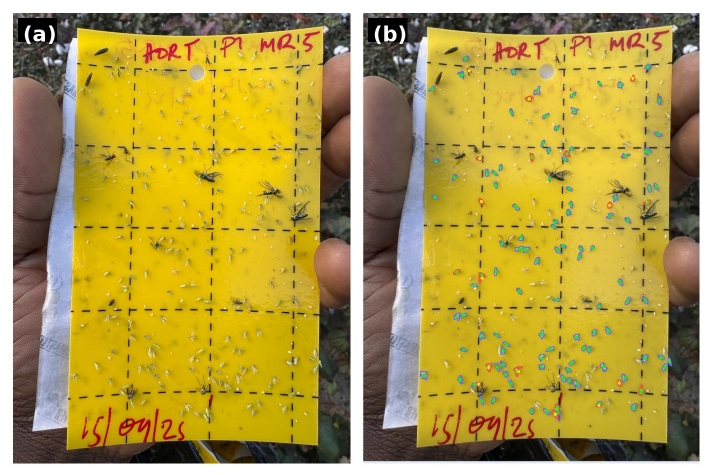}
\caption{Example of the human-in-the-loop review stage. (a) Raw field photograph of a sticky card. (b) Corresponding review view with candidate outlines overlaid on the full card. The view is produced by stitching all $512\times512$ tiles for the card and visualising model-predicted \CJ{} candidates together with candidates flagged as uncertain (within the active-learning margin band around the decision threshold).}
\label{fig:review_ui}
\end{figure*}

\subsection{Evaluation protocol and metrics}

\label{sec:e2e_eval}

\label{sec:mask_instance_eval}

\label{sec:failure_gallery}

\linelabel{revloc:26:start}\linelabel{jr11:metric_def:start}Raw candidate metrics assign one unit to each effective label. Review-weighted metrics use 1.0 for \texttt{accept/flip} and 0.4 for uncertain decisions. Exclusions follow the frozen table, including the three later-skip exceptions described above. Confusion counts, precision, recall, and F1 use one score vector and a fixed threshold of 0.50. AP is calculated from the full ranking with \texttt{average\_precision\_score}, rather than from the fixed operating point or trapezoidal integration of precision and recall. ROC-AUC also uses the score ranking and the corresponding weights.\linelabel{jr11:metric_def:end}\linelabel{revloc:26:end}

\linelabel{jr04:metrics:start}One versioned entry point generates Table 5, both views in Figure 7, and Tables S2 and S5 from the same identity-checked scores and effective labels. Thus the raw, weighted, and stratified results share candidate identities, class definitions, scores, and threshold. The r92 PR and ROC curves use those same probabilities. For the $n$ retained audit candidates, let $y_i=1$ denote CJ and $\widehat y_i=\mathbb{I}[p_i\geq0.50]$. Raw confusion entries use $w_i=1$; review-weighted entries use the action weights recorded in the frozen audit table: \[ C_{ab}^{(w)}=\sum_{i=1}^{n}w_i\,\mathbb{I}[y_i=a,\widehat y_i=b], \qquad a,b\in\{0,1\}. \] Here $\mathrm{TN}=C_{00}^{(w)}$, $\mathrm{FP}=C_{01}^{(w)}$, $\mathrm{FN}=C_{10}^{(w)}$, and $\mathrm{TP}=C_{11}^{(w)}$. The precision, recall, and F1 formulas below use the corresponding raw counts or weighted sums. Weighted AP and ROC-AUC use the same weight vector as \texttt{sample\_weight}.\linelabel{jr04:metrics:end}

\linelabel{jr04:sweep:start}\paragraph{Point-coverage sensitivity}
During revision, we re-evaluated the saved proposals at 0.2, 0.5, and 0.8 using both original CVAT point exports: 740 points on five cards. The evaluator was unchanged. It thresholds raw \texttt{xgb\_p}, applies full-image bounding-box NMS at IoU 0.5, and measures coverage using polygons where available, with a box fallback otherwise. No additional area filter or one-to-one matching was introduced. We counted score-eligible candidates before NMS separately from final predictions. This count indicates potential review volume; it is not the Top-50 list, a count of reviewed objects, or measured human time. Input hashes, arguments, and per-point and per-card outputs are retained. No model was fitted or rescored, no proposals regenerated, and no point labels changed. Table S3 and Figure S1 use the same summary.\linelabel{jr04:sweep:end}

\linelabel{jr01:definitions:start}We measured two separate ways in which a downstream miss might be available for review. Margin coverage requires a covering proposal with $|p_{\mathrm{xgb}}-0.5|\leq0.20$. Shortlist coverage requires a covering proposal in that card's saved 50-candidate list, matched by tile filename and candidate identifier. The shortlist also uses classifier--detector disagreement and its operational review score, so the two sets need not be nested. Their intersection and union describe geometric availability, not successful human correction or final-mask quality.\linelabel{jr01:definitions:end}

\linelabel{revloc:04:start}\paragraph{Instance and mask evaluation}
We exhaustively annotated visible CJ instances on IMG\_9459, IMG\_9486, and IMG\_9487 in CVAT. Targeted QA checked suspected merges, polygons without legacy points, legacy points without polygons, and repeated vertices. The reference set contains 416 instances: 141, 141, and 134 per card. Because IMG\_9487 participated in the earlier candidate and checkpoint analysis, this is a revision subset rather than an independent holdout.\linelabel{revloc:04:end}

The audit assesses automated output before corrective human review. It uses saved XGBoost scores for thresholding and NMS ordering, not fused scores or hybrid decisions. The proposal-origin limitation in Section 2.6 still applies. Predictions are mapped to full-image coordinates, thresholded, processed by bounding-box NMS at IoU 0.5, and then matched one-to-one with reference masks. Parts belonging to one instance are unioned and rasterised at native resolution using pixel-centre inclusion. Matching first maximises the number of pairs above the mask-IoU threshold and then total IoU among those maximum-cardinality assignments. The primary score and mask-match thresholds are both 0.5. Sensitivity varies the score threshold over 0.2, 0.5, and 0.8 while retaining mask IoU 0.5.

\linelabel{jr06:mask_replay:start}For a reference mask $G$ and a prediction mask $P$, mask IoU and Dice are defined as $|G\cap P|/|G\cup P|$ and $2|G\cap P|/(|G|+|P|)$, respectively. They are summarised only over matched true-positive pairs.

After NMS, a duplicate is an unmatched prediction with mask IoU of at least 0.5 with a reference instance already represented by a one-to-one match. A split requires at least two predictions $P_j$ for the same reference $G$, with $|P_j\cap G|/|P_j|\geq0.5$ for each prediction and $|(\bigcup_j P_j)\cap G|/|G|\geq0.5$; complete duplicate groups are excluded. A merge is recorded when one prediction satisfies $|P\cap G_i|/|G_i|\geq0.5$ for each of at least two reference instances. Re-execution with the original QA-approved polygons and identity-matched cached predictions reproduced the primary, sensitivity, matching, and topology outputs without model fitting or new image inference. This verifies the calculation and source consistency, not independent annotation accuracy or the quality of final outputs from the timed sessions.\linelabel{jr06:mask_replay:end}

\linelabel{revloc:48:start}\paragraph{Failure-case selection}
The gallery draws from saved matching and topology results on the same non-independent polygon subset, with score threshold, bounding-box NMS IoU, and mask-match IoU all fixed at 0.5. Gallery preparation involved no training, inference, rescoring, threshold selection, rematching, or reassignment of topology outcomes. Lists A and B contain 55 unmatched predictions and 73 unmatched references. Lists C--E contain five extra duplicates, 16 split-affected references, and three merge predictions. These lists overlap the matching outcomes: they are not additional TP/FP/FN partitions. Prediction-based counts use 398 predictions; reference-based counts use 416 insects.

The supporting gallery records contain 30 event entries, some of which refer to overlapping objects. The 12 displayed examples correspond to entries 0--9, 12 and 29 in the recorded zero-based order and come from IMG\_9459 and IMG\_9487. These records identify the examples shown; they are not evidence of agreement between independent assessors.\linelabel{revloc:48:end}

\linelabel{jr08:review:start}During revision, the first author visually inspected all 12 displayed examples and revised their written descriptions to reflect the observed mask geometry and image appearance. This was a qualitative review for illustration, not an inter-rater agreement study or an estimate of error prevalence. Appearance tags not assessed by the author were not treated as confirmed findings. The recorded tile coordinates were used to assess possible boundary clipping, without treating it as an established cause. This review did not alter the source images, reference annotations, prediction masks, classifier scores or saved matching and topology assignments.\linelabel{jr08:review:end}

The gallery illustrates selected outcomes, not appearance frequencies or causal mechanisms. We did not use the five-card point audit for gallery eligibility because a verified object-identifier crosswalk to the polygon audit is unavailable. Its 115 decision misses therefore cannot be equated with the polygon audit's 73 false negatives.

\paragraph{Classification metrics}

\[F_1(\tau)=\frac{2\,\mathrm{Precision}(\tau)\,\mathrm{Recall}(\tau)}{\mathrm{Precision}(\tau)+\mathrm{Recall}(\tau)},\qquad \tau^\ast=\arg\max_{\tau} F_1(\tau)\]

\begin{align*}
\mathrm{Precision} &= \frac{\mathrm{TP}}{\mathrm{TP}+\mathrm{FP}}, &
\mathrm{Recall} &= \frac{\mathrm{TP}}{\mathrm{TP}+\mathrm{FN}}, \\
F_1 &= \frac{2\,\mathrm{Precision}\,\mathrm{Recall}}{\mathrm{Precision}+\mathrm{Recall}}. &&
\end{align*}

\subsection{Implementation and reproducibility}

\label{sec:impl}

\linelabel{revloc:23:start}The manuscript threshold of 0.50, the r92 artefact threshold of 0.5844, and the audit-set best-F1 threshold of 0.7496 serve different purposes. The last is a retrospective diagnostic, not a selected deployment threshold.\linelabel{revloc:23:end}

\linelabel{jr11:implementation:start}COMPAG Curation is the software companion to the sticky-trap study. It contains retained research components and later release adaptations, and is distinct from the scientific r92 evidence package. The designated public materials include the native r92 inference assets and ten example photographs, not the complete research dataset. These examples support software use but do not replace the study's evaluation populations. Installing the software, reproducing saved results, and reconstructing historical training are separate tasks.

COMPAG Annotator 1.0.0rc24 is a separate general-purpose application for instance annotation in two-dimensional still images. It supports user-defined classes, manual editing, SAM2 proposals, point/box assistance, and cumulative YOLO segmentation retraining. Training uses immutable snapshots of accepted annotations from completely reviewed images, with separate source-image and group assignments for training and validation. Optional SAM3 assistance uses locally supplied weights and does not include automatic SAM3 proposal generation. Organising images into rounds is not uncertainty-based acquisition, and annotation clicks do not automatically update model weights. The application did not generate the historical study results; its software checks are not additional accuracy, efficiency, or cross-domain evidence.\linelabel{jr11:implementation:end}

The workflow uses Python, OpenCV, PyTorch/torchvision, and XGBoost. Hardware evidence is reported separately for each execution context. The historical r92 configuration requests CUDA with histogram trees, but does not establish the device used for its original fit. The controlled full ablation records XGBoost 2.1.1 CUDA training on an RTX 4090, with saved booster configurations indicating \texttt{cuda:0} and \texttt{grow\_gpu\_hist} and no detected CPU fallback. In the separate operational timing profile, SAM2 and ResNet run on CUDA while r92 uses a CPU build of XGBoost 2.1.1. No classifier or PCA fitting occurs in that profile. Its operational feature wrapper differs from the scientific audit, so its timing cannot identify the original r92 training device or duration.

\linelabel{revloc:47:start}\paragraph{Bounded runtime profile}
The AM01 record uses one copied full-resolution card, IMG\_9406, measuring 3024 $\times$ 4032 pixels and producing 48 tiles. It was selected to continue a documented workload, not as a statistically representative card. One process recorded 7.026 s of initialisation, a first-process pass, and three warm passes. Each pass reread the image and regenerated tiles, proposals, features, and temporary tables. The first pass is not a controlled cold start because operating-system and file-system caches were not controlled.\linelabel{revloc:47:end}

\linelabel{jr07:route:start}The route includes ancillary YOLO prompts, four-scale AMG, and periodic AMG recreation. Its temporary table contains 74 fields. A per-candidate adapter uses 70 fields matching the 93-predictor r92 schema, ignores four unrequested fields, and zero-fills 23 missing model inputs. This differs from the scientific audit's input handling. The profile measures that operational route; its temporary scores do not validate prediction quality. Thresholding, NMS, mask export, human review, and interface rendering are outside the endpoint.\linelabel{jr07:route:end}

\linelabel{jr07:timers:start}Timers use \texttt{time.perf\_counter\_ns}, with CUDA synchronisation around GPU stages. The direct outer timer spans full-card reading through scored-CSV serialisation, flush, and \texttt{fsync}. It includes instrumentation overhead, excludes separate initialisation and report generation, and is not obtained by adding stage medians. The classifier timer covers the row adapter and prediction-call loop but excludes input-DataFrame construction and final CSV writing. We recomputed summaries from all 32 saved stage/pass rows without a new hardware timing run. The original historical invocation lacks a verified input hash and exact orchestration snapshot, so its elapsed time has not been recovered.\linelabel{jr07:timers:end}

\linelabel{jr07:resources:start}The hardware record identifies Ubuntu 22.04.5 under WSL2, a Threadripper PRO 7945WX with 12 physical cores and 24 logical processors, 128 GiB host RAM with 62.37 GiB visible to WSL, and an RTX 4090 with 24,564 MiB device memory. Runtime versions are CPython 3.12.7, PyTorch 2.9.0+cu128, and CPU-build XGBoost 2.1.1. PyTorch allocated-memory counters include resident models and are reset at the GPU-stage boundaries. Device-wide GPU use and process RSS are sampled separately. A 0.2-s wait after acquisition produced a median interval of 0.235 s, rather than a fixed 5-Hz schedule. These sampled maxima can miss short peaks or include other device allocations. They are not additive and do not establish minimum hardware requirements.\linelabel{jr07:resources:end}

\begin{table}[!htbp]
\centering
\caption{Candidate-level audit set constructed from 10 fully reviewed cards. Counts reflect the frozen effective-label table, not a newly resolved latest-event population; three later-skip exceptions are described in the review-log paragraph. ``Border-or-tiny'' flags candidates that touch a tile boundary (within 4 px) or are very small ($\min(w,h)<32$ px or $wh<1500$ px$^2$).}

\label{tab:dataset_review}
\begin{tabular}{l r}
\toprule
Cards (full images) & 10 \\
Candidates in pool (total) & 10{,}196 \\
Labelled candidates in frozen audit & 10{,}097 \\
Excluded from frozen audit & 99 \\
Reviewed coverage (\%) & 99.0 \\
\CJ\ positives / \NonCJ\ negatives & 2{,}032 / 8{,}065 \\
\CJ\ prevalence & 0.201 \\
Flagged border-or-tiny candidates & 8{,}097 \\
Border-or-tiny rate & 0.794 \\
\bottomrule
\end{tabular}

\vspace{3pt}
\footnotesize
%\emph{Note:} Source file: \texttt{\detokenize{testset_stats__xgb_recall.csv}}.

\end{table}

\begin{table*}[t]
\centering
\footnotesize
\setlength{\tabcolsep}{4pt}
\renewcommand{\arraystretch}{1.08}
\caption{Configuration summary for the reported workflow. The classifier row distinguishes recorded r92 settings from optional trainer capabilities; configuration is not proof of historical execution. Further settings appear in Supplementary Table~S1, and historical preprocessing limits in Supplementary Table~\ref{tab:supp_pca_provenance}.}
\label{tab:config_repro}
\begin{tabularx}{\textwidth}{>{\raggedright\arraybackslash}p{0.23\textwidth} X}
\toprule
\textbf{Stage} & \textbf{Key settings} \\
\midrule
\textbf{Preprocessing} & Card warp (HSV): lower [15, 40, 60], upper [40, 255, 255]; \texttt{approxPolyDP} $\epsilon=0.02\times$ perimeter (fallback: identity warp). \newline
Dashed grid: expected 5 horizontal / 3 vertical lines; smoothing $\sigma=6$; spacing tolerance 0.15; acceptance threshold 0.10. \\
\textbf{Tiling} & Tile $512\times512$ px; stride 512 for the main grid; for full coverage, the last tile on each axis is aligned to the far edge (may create slight overlap on boundary tiles); edge-value padding when a crop is smaller than $512\times512$ (\texttt{pad=edge}); deterministic naming \texttt{<base>\_y<yyyyy>x<xxxxx>.jpg}. \\
\textbf{\SAM\ proposals} & SAM~2.1 (Hiera-L); documented policy \texttt{sam2\_policy=both} (AMG plus optional box prompts). Saved prompt outputs preclude an AMG-only historical claim; per-candidate source inventory remains unverified. \newline
AMG (recall): \texttt{points\_per\_side}=64, \texttt{points\_per\_batch}=512, \texttt{pred\_iou\_thresh}=0.80, \texttt{stability\_score\_thresh}=0.88, \texttt{crop\_overlap\_ratio}=0.40, \texttt{exclude\_largest=false}; default \texttt{ms\_scales}=\{1.0\}; \texttt{crop\_n\_layers}=0. \\
\textbf{Features} & \texttt{feature\_mode=ultra}; embeddings: ImageNet-pretrained \texttt{resnet50}; \texttt{PAD\_FRAC}=0.10; PCA $k=32$; stage-specific feature contract in Table~\ref{tab:supp_feature_contract}. \newline
Export-only multi-scale crops: \texttt{MULTISCALE\_SCALES}=[0.67, 0.80, 1.00, 1.25]. \\
\textbf{\xgb\ model} & Binary logistic objective; configured metric \texttt{aucpr}; r92: \path{param_source=prev_best}, 93 features, 796 selected trees. \newline
Configured r92 policy: \path{scale_pos_weight=1.0}, review weighting, optional Safe-SMOTE; early stopping 30 rounds with intended validation fraction 0.30. Fivefold/30-setting search is an optional trainer branch, not an established r92 search. \newline
Inference: \texttt{use\_xgb\_inference=true}, $\tau_{\mathrm{xgb}}=0.50$. \\
\textbf{\yolo{} support and score scope} & Implemented box prompting and hybrid decisions; no controlled support/no-support performance comparison. Scientific metrics use \xgb{} scores on saved candidates, without fused scores or hybrid decisions. \newline Optional operational settings are documented in Supplementary Table~S1; their presence does not authenticate each historical invocation. \\
\textbf{\AL\ + human review} & Five-card operational archive: $K=50$ per card; $m=0.20$; review-score uncertainty plus \xgb--\yolo{} disagreement. Logs record \texttt{only\_uncertain=True}, \texttt{disagreement=True}, and \texttt{disagree\_abs=0.55}; uncertainty filtering does not exclude disagreement-selected candidates. \newline
Review-tag multipliers: accept/flip 1.0; sus\_* 0.4; skip 0.0. These are separate from other training-weight factors. \\
\bottomrule
\end{tabularx}
\renewcommand{\arraystretch}{1.0}
\end{table*}

\section{Results}

We report three distinct aspects of quality. Candidate metrics measure CJ/non-CJ discrimination among existing proposals. The five-card point audit measures proposal and final point coverage. The three-card polygon audit measures automated instance output and overlap among matched masks before corrective review. Human effort, candidate-volume proxies, and computer runtime are reported separately because they describe different costs.

\linelabel{revloc:31:start}The results concern the archived workflow, the specified revision audits, and the bounded engineering profile. Later annotation-software tests, synthetic transfer tests, and diagnostic prompted-SAM experiments are not included as scientific results. Software checks do not establish mask quality, unaided object discovery, or annotation-time savings. Reusing cards or annotations also does not create independent validation. Historical YOLO-support evidence concerns proposal origin; the scientific scoring of those saved candidates remains XGBoost-only.\linelabel{revloc:31:end}

\subsection{Retrospective candidate audit and pool characteristics}

The ten reviewed cards contain 10,196 candidate instances. The frozen effective-label table includes 10,097 candidates, or 99.0\% of the pool, with the three later-skip exceptions described in Methods. CJ prevalence is 0.201: 2,032 of the 10,097 labelled candidates.

The \texttt{border-or-tiny} flag is present in 0.794 of the full pool. This is the frequency of a composite flag, not a measured fragmentation rate. Proximity to a tile boundary or small bounding dimensions or area can trigger the flag, including for a complete small insect. Tiling-related fragmentation is one possible contributor. Flagged candidates are retained to avoid discarding possible targets and are handled through review and evaluation-stage NMS. Table S2 compares discrimination in the flagged and complementary subsets.

\subsection{Pilot human-effort audit}

\label{sec:effort_results}

The three-card pilot compares two different tasks performed by the first author: CJ-only bounding-box work in CVAT and review of both CJ and non-CJ candidates. Review logs use an XGBoost threshold of 0.40; the separate automated quality audit uses 0.50. The tasks differ in output format, annotation unit, and workload. Both time estimates use the 100-s interaction-gap rule, but no matched-mask or multi-annotator timing study was performed.

Reconstruction from the selected logs gives 14.62--16.14 min of manual job activity and 1.42--4.20 min for 24--73 manual review actions. Rectangle-creation counts agree with the reported 132--140 boxes, although the final exports were not independently recounted for class and geometry. The resulting ratios are 3.84--10.32, with time differences of 74.0--90.3\% (Table 3; Fig. 4). Accept/flip counts are 18/55, 27/34, and 10/14 for IMG\_9459, IMG\_9486, and IMG\_9487. No uncertain or skip actions remain in the selected manual-action streams. All excluded rows are explicitly automatic, so the burst heuristic does not affect these estimates.

These observations describe the pilot tasks. They do not isolate the effect of verification instead of drawing, explain variation between cards, or predict savings for additional objects or annotators. Seconds per box and seconds per action also use different denominators. The separate point and polygon audits assess automated output, not the quality of the final exports from these timed sessions.

\begin{table*}[t]
\centering
\small
\caption{Unmatched three-card pilot reported for the first author. Manual time spans \CJ-only CVAT bounding-box job events; review time spans retained manual \CJ/\NonCJ{} actions at threshold 0.40. Both use the 100-s idle rule. Explicit automatic rows are excluded; complete preparation, correction and bulk-handling costs are not measured. Box counts are corroborated by creation events, not a final-export recount. Ratios and percentage differences are task-specific, not evidence of equivalent final-mask quality or general time savings. The separate automated-mask audit uses threshold 0.50.}

\label{tab:human_effort}
\begin{tabular}{lrrrrrrr}
\toprule
Card & Manual min & CJ boxes & Review min & Manual actions & Excluded rows & Time ratio & Difference (\%) \\
\midrule
IMG\_9459 & 16.14 & 140 & 4.20 & 73 & 1{,}723 & 3.84 & 74.0 \\
IMG\_9486 & 15.19 & 132 & 3.28 & 61 & 1{,}252 & 4.63 & 78.4 \\
IMG\_9487 & 14.62 & 135 & 1.42 & 24 & 1{,}346 & 10.32 & 90.3 \\
\bottomrule
\end{tabular}

\vspace{3pt}
\footnotesize
%\emph{Source:} Per-card \texttt{effort\_summary.csv} files generated by \texttt{quantify\_human\_effort.py} from CVAT event logs, CVAT annotation exports, and the review audit log (\texttt{review\_labels.csv}).\par
\end{table*}

\begin{figure*}[t]
\centering
\begin{subfigure}[t]{0.49\textwidth}
  \centering
  \includegraphics[width=\linewidth]{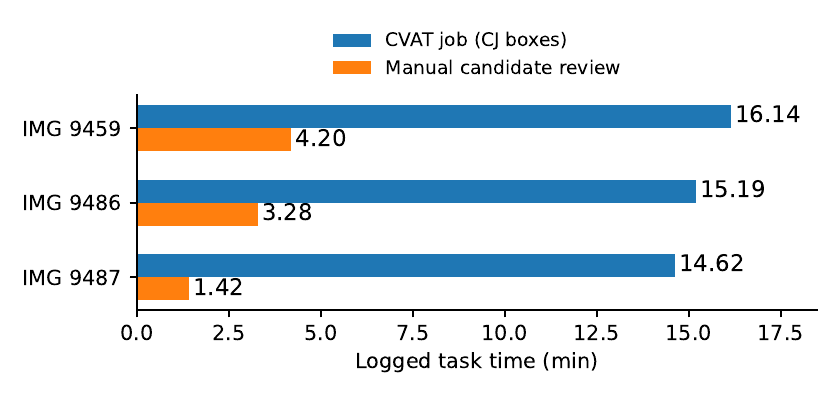}
  \caption{Logged task time (unequal tasks).}
\end{subfigure}\hfill
\begin{subfigure}[t]{0.49\textwidth}
  \centering
  \includegraphics[width=\linewidth]{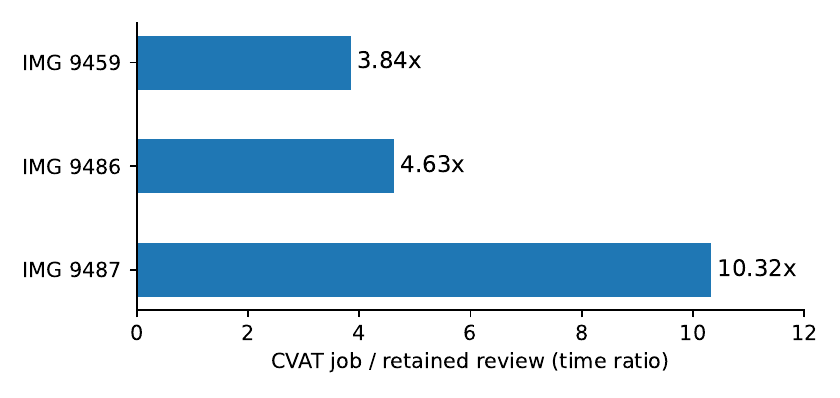}
  \caption{Within-pilot time ratio $T_{\mathrm{manual}}/T_{\mathrm{review}}$.}
\end{subfigure}
\caption{Unmatched three-card pilot reported for one annotator (the first author): \CJ-only manual bounding-box job activity versus \CJ/\NonCJ{} candidate review at the logged threshold 0.40. Values are the independently reproduced interaction-gap estimates with a 100-s idle threshold and explicit automatic/bulk-row exclusions. Manual time covers recorded job activity including loading, saving and export; review time covers retained manual actions. They are task-specific observations, not general annotation-speedup, machine-runtime or final-quality estimates.}
\label{fig:human_effort}
\end{figure*}

\begin{table*}[t]
\centering
\small
\caption{Scope of the human-effort evidence. Human actions, automatic operations and output quality answer different questions.}
\label{tab:effort_accounting}
\begin{tabularx}{\textwidth}{@{}p{0.21\textwidth}X X@{}}
\toprule
Category & Recorded or assessed & Scope and exclusions \\
\midrule
Manual CVAT job & Event-log estimates and rectangle-event counts reproduce the selected summaries (Table~\ref{tab:human_effort}). & One reported annotator; \CJ-only boxes, not a matched final-mask baseline; final box geometry/class not independently recounted. \\
Candidate review / bulk & The first author confirmed \CJ/\NonCJ{} labels. Logs record threshold 0.40 and 73 / 61 / 24 manual actions; 1{,}723 / 1{,}252 / 1{,}346 explicit automatic rows are excluded. & No complete measurement of residual search, boundary/duplicate correction, preparation or bulk initiation/checking; no inference of manual checking of every automatic label. \\
Automated output quality & Separate point and polygon audits; the primary polygon result uses 416 GT and score threshold 0.50 (Table~\ref{tab:instance_mask_eval}). & Pre-corrective-review diagnostic quality, not the quality of the timed final exports; reference annotation is not reviewed pipeline output. \\
Final reviewed-output QA & No independent final-quality assessment was established for the timed session exports. & Equal-quality final datasets, a matched final-mask/time comparison and general annotation-time savings are not claimed. \\
\bottomrule
\end{tabularx}
\end{table*}

\subsection{Candidate-level \CJ\ classification performance}

We retrospectively rescored ten archived XGBoost checkpoints on the same 10,097-candidate audit. Three rows---r74, r76, and r82---lack 13 required GV inputs and remain diagnostic. Among the seven checkpoints with all expected column names available, r92 has the highest AP, 0.9745, and ROC-AUC 0.9943. The highest F1 at 0.50 belongs to r112, at 0.9337 (Table 5). Thus r92 is not best on every measure. Figure 5 shows its PR and ROC curves alone, without pooled cross-checkpoint bands.

This comparison does not independently select a model. The earlier notebook ranked 134 models by audit AP, while Table 5 reports the separate ten-checkpoint revision comparison. We did not recover a training-only rule fixing r92 before audit inspection. Its results must therefore be interpreted retrospectively.

Column availability also differs from complete measurement. The eight gate columns in r92's audit input are empty and replaced by fitted medians; 85 other predictors are populated. Replaying this preparation reproduces the saved scores, but does not establish the same feature-generation process as training.

At 0.50, raw TN/FP/FN/TP are 7,849/216/69/1,963, giving precision 0.9009, recall 0.9660, and F1 0.9323. Review-weighted precision, recall, and F1 are 0.9007, 0.9663, and 0.9323. AP is 0.9745 with unit weights and 0.9746 with review weights. Weighting has little effect on these aggregate results. The retrospective best-F1 point is 0.9371 at threshold 0.7496; downstream manuscript results retain 0.50.

We did not measure the prevalence of particular visual appearances among candidate errors. The separate polygon gallery illustrates selected matching and topology outcomes, not the dominant causes of candidate FP or FN. Figure 6 shows the seven column-complete checkpoints. Their AP values are close, but the display does not establish matched historical training or complete observed values in every input column.

\begin{figure*}[t]
\centering
\begin{subfigure}[t]{0.49\textwidth}
  \centering
  \includegraphics[width=\linewidth]{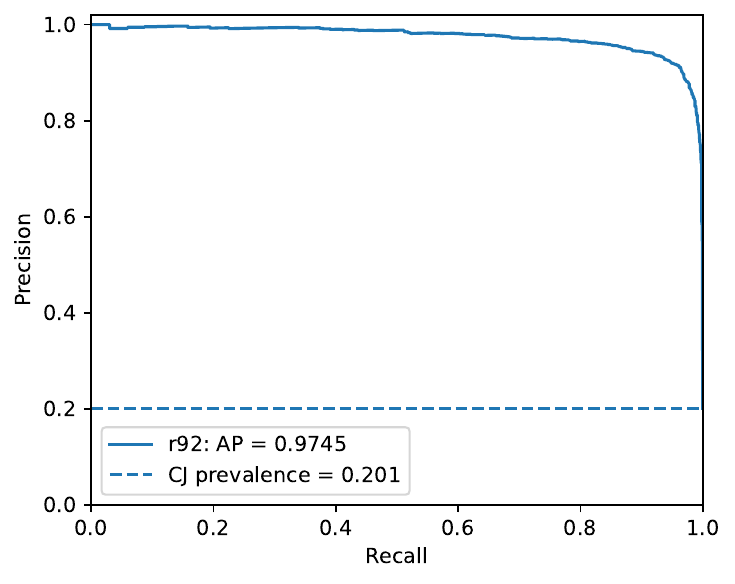}
  \caption{r92 precision--recall curve.}
\end{subfigure}\hfill
\begin{subfigure}[t]{0.49\textwidth}
  \centering
  \includegraphics[width=\linewidth]{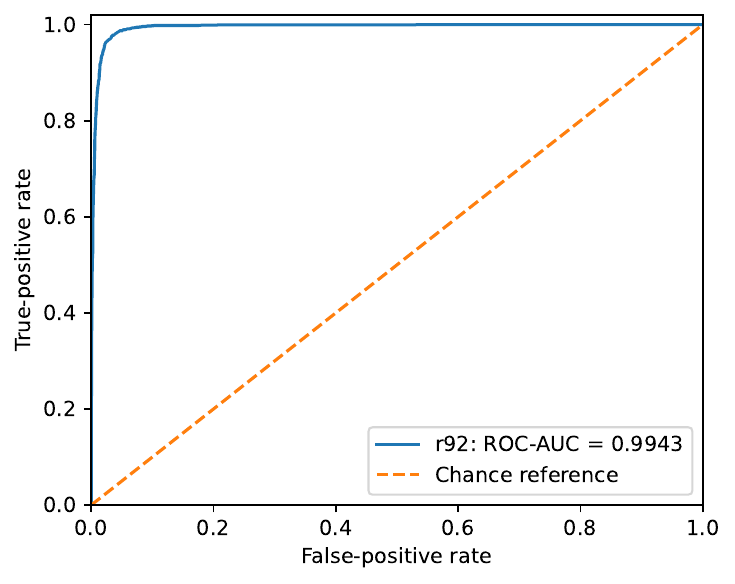}
  \caption{r92 ROC curve.}
\end{subfigure}
\caption{Candidate-audit discrimination for the retained r92 checkpoint on the same 10,097 labelled candidates used in Table~\ref{tab:perf_summary}. Both panels use the canonical, median-imputed score vector: (a) precision--recall and (b) ROC. The dashed references show CJ prevalence and the chance ROC diagonal, respectively; no cross-checkpoint mean, standard-deviation band or confidence interval is shown. Checkpoint selection remains retrospective.}
\label{fig:pr_roc}
\end{figure*}

\begin{figure}[!htbp]
\centering
\includegraphics[width=0.85\linewidth]{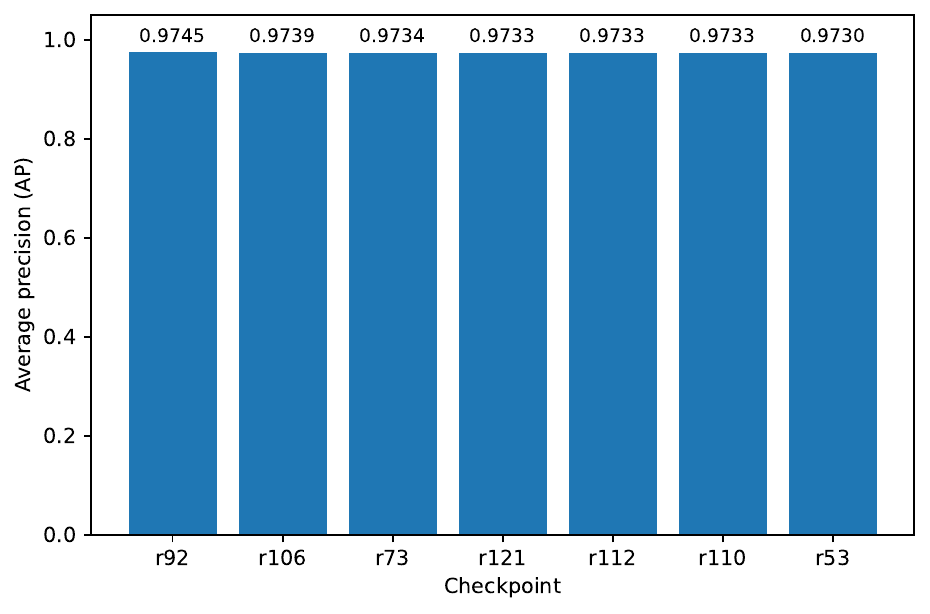}
\caption{Average precision from the canonical retained scores for seven named checkpoints: r53, r73, r92, r106, r110, r112 and r121 (ordered by AP). Each has all expected input column names available; this does not mean every value was measured or that historical training was matched. In particular, r92 uses median-imputed gate inputs (Table~\ref{tab:supp_feature_contract}). The three GV-incomplete rows of Table~\ref{tab:perf_summary} are excluded from these bars, not from the archived diagnostic record.}
\label{fig:topk}
\end{figure}

\begin{figure*}[!htbp]
\centering
\begin{subfigure}[t]{0.48\textwidth}
\centering\includegraphics[width=\linewidth]{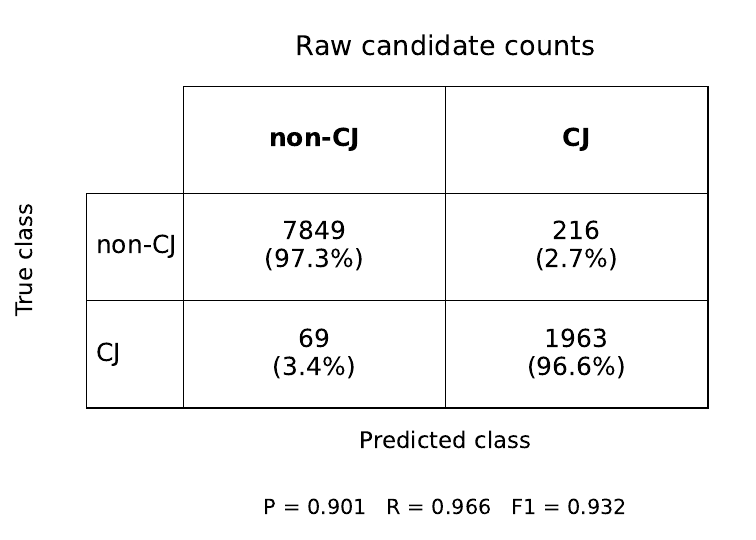}
\caption{Raw counts.}
\end{subfigure}\hfill
\begin{subfigure}[t]{0.48\textwidth}
\centering\includegraphics[width=\linewidth]{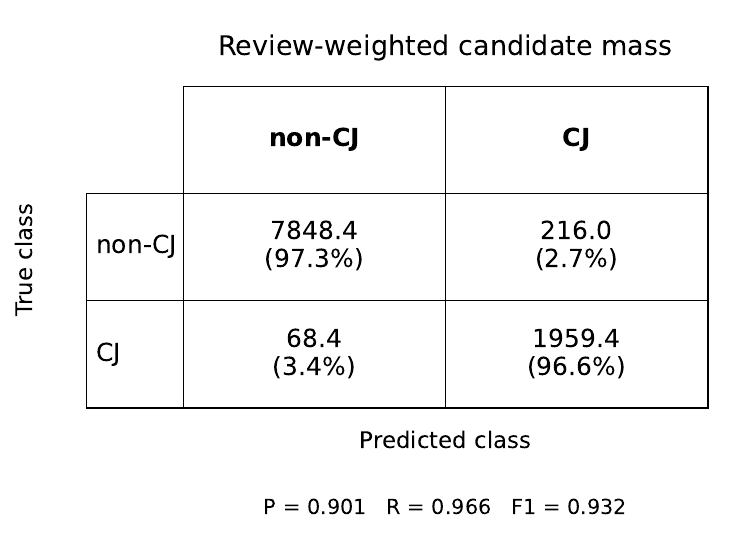}
\caption{Review-weighted mass.}
\end{subfigure}
\caption{Candidate-level confusion matrices for the r92 checkpoint on the 10-card audit set at fixed $\tau=0.50$. (a) Raw integer counts. (b) Review-weighted candidate mass (accept/flip = 1.0; suspected decisions = 0.4; exclusions follow the frozen effective-label table). Percentages are normalised within each true-class row. The audit uses the retained model and median-imputation rule documented in Table~\ref{tab:supp_feature_contract}.}
\label{fig:confmat}
\end{figure*}

\begin{table*}[t]
\centering
\footnotesize
\setlength{\tabcolsep}{4pt}
\caption{Retrospective candidate-level audit of archived \xgb{} checkpoints on the same 10-card population ($n=10{,}097$; 2{,}032 \CJ). Values are raw, one-candidate-one-unit metrics; AP denotes average precision computed with \texttt{average\_precision\_score}. Precision, recall, and F1 use fixed $\tau=0.50$. This table is descriptive and is not an independent checkpoint-selection test. The r92 row uses eight median-imputed gate inputs (Table~\ref{tab:supp_feature_contract}); column completeness must not be read as value completeness. $\dagger$The archived r74, r76, and r82 models expected 13 \texttt{gv\_*} features absent from the audit table and supplied as NaN. Their values are retained only as diagnostics and excluded from comparisons requiring all recorded input columns. The seven unmarked rows meet that column-completeness condition; this does not authenticate identical historical training conditions or preprocessing.}

\label{tab:perf_summary}
\begin{tabular}{r r r r r r}
\toprule
Round & AP & ROC-AUC & Prec.@0.50 & Rec.@0.50 & F1@0.50 \\
\midrule
% BEGIN GENERATED Table5_rows.tex
92 & 0.9745 & 0.9943 & 0.9009 & 0.9660 & 0.9323 \\
76$^{\dagger}$ & 0.9742 & 0.9942 & 0.8892 & 0.9719 & 0.9288 \\
106 & 0.9739 & 0.9942 & 0.8852 & 0.9715 & 0.9263 \\
73 & 0.9734 & 0.9941 & 0.8806 & 0.9724 & 0.9242 \\
121 & 0.9733 & 0.9931 & 0.9216 & 0.9080 & 0.9147 \\
82$^{\dagger}$ & 0.9733 & 0.9942 & 0.9009 & 0.9660 & 0.9323 \\
112 & 0.9733 & 0.9939 & 0.8996 & 0.9705 & 0.9337 \\
110 & 0.9733 & 0.9941 & 0.8832 & 0.9749 & 0.9268 \\
74$^{\dagger}$ & 0.9732 & 0.9941 & 0.8766 & 0.9719 & 0.9218 \\
53 & 0.9730 & 0.9939 & 0.8810 & 0.9724 & 0.9244 \\
% END GENERATED Table5_rows.tex
\bottomrule
\end{tabular}
\end{table*}

\subsection{Controlled candidate-classifier ablation}

\label{sec:ablation_results}

The newly fitted Full reference achieved AP 0.976616, recall 0.980807, and F1 0.921832 at 0.5 (Table 6). The manual-feature subset achieved AP 0.977276, a difference of +0.000659 with a 95\% interval of [-0.005118, 0.005074]. Its recall and F1 difference intervals also include zero. These contrasts provide no clear evidence that the combined representation improves on the manual subset, that the manual subset is superior, or that the two are formally equivalent.

\linelabel{jr05:results:start}The deep-feature subset performed worse under this fixed preparation. Relative to Full, AP decreased by 0.289166, recall by 0.229823, and F1 by 0.265205, with the intervals reported in Table 6 excluding zero. This result alone does not demonstrate a benefit from adding deep features to the manual subset.\linelabel{jr05:results:end}

Colour removal had the largest observed effect among engineered-family removals, reducing AP by 0.097824, recall by 0.126969, and F1 by 0.098191. Shape removal produced a smaller AP decrease of 0.004380, while its recall and F1 intervals include zero. Texture and embedding-similarity removals produced intervals including zero for all three measures. Removing training weights or Safe-SMOTE led to small recall decreases of 0.004921 and 0.001969, respectively; their AP and F1 intervals include zero.

The exploratory \texttt{no\_deep\_pca\_features} configuration achieved AP 0.976042, recall 0.984252, and F1 0.925283. Its AP, recall, and F1 differences from Full are -0.000574, +0.003445, and +0.003452, with all three intervals including zero. This removes PCA-derived columns from a fixed table. It is not the planned raw-embedding no-PCA comparison, which was not run because the required four-scale row alignment remains unavailable. No result is supplied for that unperformed contrast.

\begin{table*}[t]
\centering
\scriptsize
\setlength{\tabcolsep}{3pt}
\renewcommand{\arraystretch}{1.18}
\caption{Retained-column and training contrasts on the 10-card candidate audit ($n=10{,}097$; 2{,}032 \CJ{} positives). AP is threshold-free; recall and F1 use $\tau=0.5$. In each metric column, the first line is the point estimate and the second is the variant-minus-full difference with its paired card-cluster bootstrap 95\% confidence interval (10{,}000 prediction-only replicates; no retraining). Intervals are descriptive, not multiplicity-adjusted; no $p$-values were computed. Feature subsets use shared full-space preparation and dependency-aware removal (Section~\ref{sec:ablation_methods}), not independently prepared reduced-space pipelines. The exploratory \texttt{no\_deep\_pca\_features} result is excluded from this table.}
\label{tab:full_ablation}
\begin{tabularx}{\textwidth}{@{}>{\raggedright\arraybackslash}p{0.22\textwidth} *{3}{>{\centering\arraybackslash}X}@{}}
\toprule
\textbf{Configuration} & \shortstack{\textbf{AP}\\$\boldsymbol{\Delta}$ \textbf{[95\% CI]}} & \shortstack{\textbf{Recall}\\$\boldsymbol{\Delta}$ \textbf{[95\% CI]}} & \shortstack{\textbf{F1}\\$\boldsymbol{\Delta}$ \textbf{[95\% CI]}} \\
\midrule
Full reference (93) & \shortstack{0.976616\\\textit{reference}} & \shortstack{0.980807\\\textit{reference}} & \shortstack{0.921832\\\textit{reference}} \\
Manual-feature subset (57) & \shortstack{0.977276\\$+0.000659$ [$-0.005118$, $0.005074$]} & \shortstack{0.979823\\$-0.000984$ [$-0.004754$, $0.002567$]} & \shortstack{0.924541\\$+0.002710$ [$-0.002892$, $0.010220$]} \\
Deep-feature subset (35) & \shortstack{0.687450\\$-0.289166$ [$-0.363355$, $-0.238457$]} & \shortstack{0.750984\\$-0.229823$ [$-0.249587$, $-0.202230$]} & \shortstack{0.656627\\$-0.265205$ [$-0.317519$, $-0.231367$]} \\
Without colour & \shortstack{0.878792\\$-0.097824$ [$-0.141412$, $-0.072335$]} & \shortstack{0.853839\\$-0.126969$ [$-0.165824$, $-0.093348$]} & \shortstack{0.823641\\$-0.098191$ [$-0.116754$, $-0.077784$]} \\
Without shape & \shortstack{0.972236\\$-0.004380$ [$-0.009795$, $-0.001338$]} & \shortstack{0.976870\\$-0.003937$ [$-0.011686$, $0.005314$]} & \shortstack{0.915802\\$-0.006030$ [$-0.013587$, $0.002861$]} \\
Without texture & \shortstack{0.974466\\$-0.002150$ [$-0.006206$, $0.000506$]} & \shortstack{0.978346\\$-0.002461$ [$-0.010938$, $0.003318$]} & \shortstack{0.924651\\$+0.002820$ [$-0.001579$, $0.007320$]} \\
Without embedding similarity & \shortstack{0.975668\\$-0.000948$ [$-0.005142$, $0.001251$]} & \shortstack{0.977362\\$-0.003445$ [$-0.010539$, $0.002598$]} & \shortstack{0.922648\\$+0.000816$ [$-0.005052$, $0.007897$]} \\
Without review-aware weights & \shortstack{0.975534\\$-0.001082$ [$-0.005872$, $0.002062$]} & \shortstack{0.975886\\$-0.004921$ [$-0.011264$, $-0.001829$]} & \shortstack{0.924691\\$+0.002859$ [$-0.000386$, $0.006929$]} \\
Without Safe-SMOTE & \shortstack{0.975628\\$-0.000988$ [$-0.005191$, $0.001307$]} & \shortstack{0.978839\\$-0.001969$ [$-0.004160$, $-0.000574$]} & \shortstack{0.923184\\$+0.001352$ [$-0.003459$, $0.005561$]} \\
\bottomrule
\end{tabularx}
\renewcommand{\arraystretch}{1.0}
\end{table*}

\subsection{Proposal coverage and final point-coverage recall}

The five-card point audit asks whether an insect is covered by a proposal and whether it remains covered after score thresholding and NMS. Three cards lie outside the candidate audit, while IMG\_9406 and IMG\_9487 overlap it. The audit is therefore diagnostic rather than an independent model-selection test. Point coverage does not measure instance precision, duplication, or boundary accuracy.

At 0.50, final coverage is 622/740, or 0.841, compared with proposal coverage of 737/740, or 0.996. Only three insects lack a covering proposal; 115 additional misses arise downstream. Per-card final recall ranges from 0.789 to 0.930.

\linelabel{jr04:s3results:start}Re-evaluation at 0.2, 0.5, and 0.8 gives 668, 622, and 551 covered points. Mean score-eligible counts before NMS are 335.6, 302.8, and 258.2 per card. At 0.50, the per-point results reproduce the saved audit. The canonical result at 0.80 remains 551/740. Recovered geometry explains the historical 552: point 98 on IMG\_9487 lies inside the associated box but outside its polygon, and that candidate survives both checked NMS methods. The historical configuration matched the aggregate result at 0.50 despite opposing per-card discrepancies. Aggregate agreement therefore did not establish the same evaluation procedure.\linelabel{jr04:s3results:end}

\linelabel{jr01:results:start}Of the 115 downstream misses, 27 have a covering proposal in the raw-XGBoost margin and 25 have one in the archived Top-50 list. Nine satisfy both conditions. Their union is 43: 18 margin-only, 16 shortlist-only, and nine shared cases. Only the 25 shortlist-covered misses were represented by a covering candidate in the actual saved list. The union must not be interpreted as the number surfaced within the 50-candidate budget. These counts describe geometric availability for review, not observed correction by an annotator.\linelabel{jr01:results:end}

\begin{table*}[t]
\centering
\small
\setlength{\tabcolsep}{4pt}
\caption{Diagnostic point-coverage audit on five point-annotated cards (Section~\ref{sec:e2e_eval}). IMG\_9406 and IMG\_9487 overlap the candidate audit. Proposal coverage uses any proposal before thresholding; final point recall uses raw \xgb{} scores at $\tau=0.5$ and full-image bounding-box NMS at IoU 0.5. XGB-margin and saved Top-50 columns count decision-stage misses with at least one covering proposal. The former uses raw $p_{\mathrm{xgb}}\in[0.30,0.70]$; the latter uses membership of the archived uncertainty/disagreement shortlist. These columns need not be nested. Proposal misses are excluded from both counts.}
\label{tab:e2e_points}
\begin{tabular}{l r r r r r r r}
\toprule
Card & \#GT points & Recall @ $\tau{=}0.5$ & Proposal cov. & Proposal misses & Decision misses & \shortstack{XGB-margin\\coverage} & \shortstack{Saved Top-50\\coverage} \\
\midrule
9406 & 228 & 0.789 (180/228) & 1.000 (228/228) & 0 & 48 & 9 & 10 \\
9459 & 130 & 0.838 (109/130) & 1.000 (130/130) & 0 & 21 & 4 & 4 \\
9460 & 124 & 0.798 (99/124)  & 1.000 (124/124) & 0 & 25 & 9 & 8 \\
9486 & 129 & 0.884 (114/129) & 0.984 (127/129) & 2 & 13 & 3 & 0 \\
9487 & 129 & 0.930 (120/129) & 0.992 (128/129) & 1 & 8  & 2 & 3 \\
\midrule
\textbf{All (micro)} & \textbf{740} & \textbf{0.841 (622/740)} & \textbf{0.996 (737/740)} & \textbf{3} & \textbf{115} & \textbf{27} & \textbf{25} \\
\bottomrule
\end{tabular}
\vspace{3pt}
\footnotesize
%\emph{Note:} Source files: per-card \texttt{summary\_\_xgb.csv} and \texttt{points\_detail\_\_xgb.csv} from the end-to-end evaluation outputs.
\end{table*}

\begin{figure*}[t]
\centering
\begin{subfigure}[t]{0.48\textwidth}
  \centering
  \includegraphics[width=\linewidth]{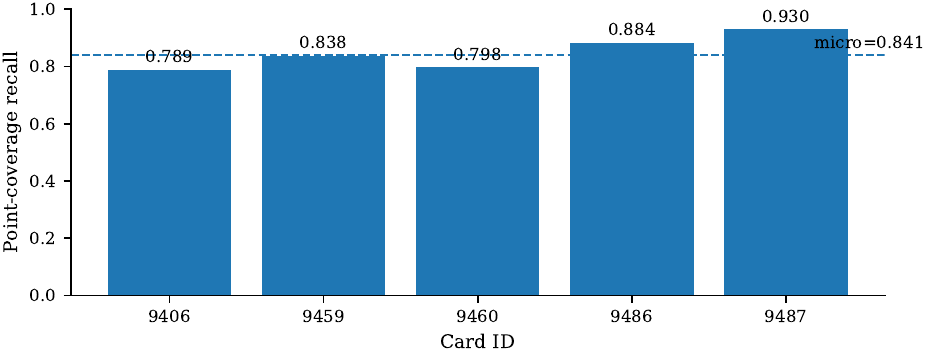}
  \caption{Per-card point-coverage recall (pooled micro-average shown as a dashed line).}
  \label{fig:e2e_recall_bar}
\end{subfigure}\hfill
\begin{subfigure}[t]{0.48\textwidth}
  \centering
  \includegraphics[width=\linewidth]{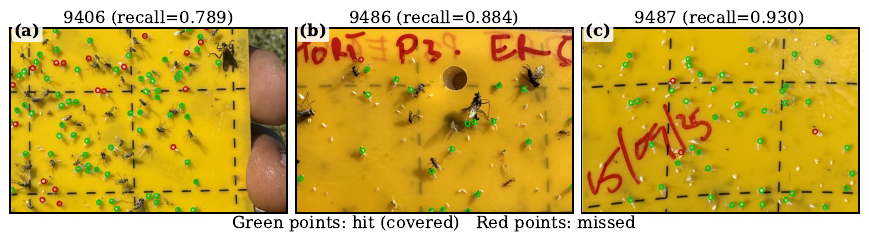}
  \caption{Zoom-in crops showing detected (green) vs missed (red) point annotations.}
  \label{fig:e2e_zoom_examples}
\end{subfigure}
\caption{Diagnostic point-coverage audit on five cards at \texttt{stage=xgb}, $\tau=0.5$. Panel (a) summarises point-coverage recall by card; panel (b) provides qualitative examples (best/worst/proposal-miss cases). This analysis does not measure instance precision or mask-boundary quality.}
\label{fig:e2e_recall_and_zoom}
\end{figure*}

\subsection{Exhaustive instance- and mask-level validation}

At the primary score and mask-match thresholds of 0.5, NMS reduces 828 score-eligible predictions to 398 full-image predictions. Matching them to 416 reference insects gives 343 TP, 55 FP, and 73 FN: micro precision 0.862, recall 0.825, and F1 0.843. Across matched true positives, mean IoU and Dice are 0.747 and 0.852, with medians of 0.760 and 0.864. Per-card F1 ranges from 0.796 to 0.881 and mean IoU from 0.734 to 0.759.

The topology diagnostics identify five extra duplicate predictions, 16 split-affected references, and three merge predictions. Their rates are 1.3\% of predictions, 3.8\% of references, and 0.8\% of predictions, respectively. These categories can overlap and do not form additional TP/FP/FN partitions.

Lowering the score threshold to 0.2 raises recall to 0.873 and the pre-NMS count to 903. Raising it to 0.8 increases precision to 0.878 but lowers recall to 0.724, with 704 pre-NMS predictions (Table S4). Conditional overlap averages change little, although the matched instances differ. Prediction counts indicate possible review volume, not measured time. All results remain confined to this small, non-independent revision subset.

\linelabel{jr08:gallery:start}\paragraph{Failure gallery}
Figure 9 contains 12 selected class records: FP outcomes in (a,b), FN outcomes in (c,d,l), extra duplicates in (e,f), split events in (g,h,k), and merges in (i,j). The author noted glare in (a), possible tile clipping in (b,c), adjacent-object inclusion in (e,g), incomplete leg coverage in (f), and the displayed one-to-many or many-to-one geometry in (h--k). Original coordinates show the reference crossing the tile edge in (b,c), while the prediction approaches it. This supports possible clipping but does not establish the cause.\linelabel{jr08:gallery:end}

Panels (d,l) show references alone because no retained final prediction has positive mask overlap. They do not prove that an upstream proposal never existed. Panels (c,g) show the same reference insect under overlapping event definitions. The observations clarify the examples without changing evaluation assignments or estimating error prevalence.

\begin{table*}[t]
\centering
\scriptsize
\setlength{\tabcolsep}{2.8pt}
\renewcommand{\arraystretch}{1.12}
\caption{End-to-end instance- and mask-level validation of automated pipeline output on the exhaustively polygon-annotated three-card revision subset at $\tau=0.5$ and a mask-IoU matching threshold of 0.5. IoU and Dice are conditional means over one-to-one matched true-positive masks. Duplicate and merge percentages use final predictions as the denominator; split percentages use ground-truth instances. Topology event categories are diagnostic and need not be mutually exclusive.}
\label{tab:instance_mask_eval}
\begin{tabular}{l r r r r r r r r r r r}
\toprule
Card & GT & Pred. & TP/FP/FN & Prec. & Rec. & F1 & IoU & Dice & Dup. $n$ (\%) & Split $n$ (\%) & Merge $n$ (\%) \\
\midrule
IMG\_9459 & 141 & 124 & 113/11/28 & 0.911 & 0.801 & 0.853 & 0.746 & 0.851 & 1 (0.8) & 4 (2.8) & 2 (1.6) \\
IMG\_9486 & 141 & 138 & 111/27/30 & 0.804 & 0.787 & 0.796 & 0.734 & 0.844 & 2 (1.4) & 7 (5.0) & 0 (0.0) \\
IMG\_9487 & 134 & 136 & 119/17/15 & 0.875 & 0.888 & 0.881 & 0.759 & 0.860 & 2 (1.5) & 5 (3.7) & 1 (0.7) \\
\midrule
\textbf{All (micro)} & \textbf{416} & \textbf{398} & \textbf{343/55/73} & \textbf{0.862} & \textbf{0.825} & \textbf{0.843} & \textbf{0.747} & \textbf{0.852} & \textbf{5 (1.3)} & \textbf{16 (3.8)} & \textbf{3 (0.8)} \\
\bottomrule
\end{tabular}
\end{table*}

\begin{figure*}[p]
\centering
\includegraphics[width=0.99\textwidth,height=0.86\textheight,keepaspectratio]{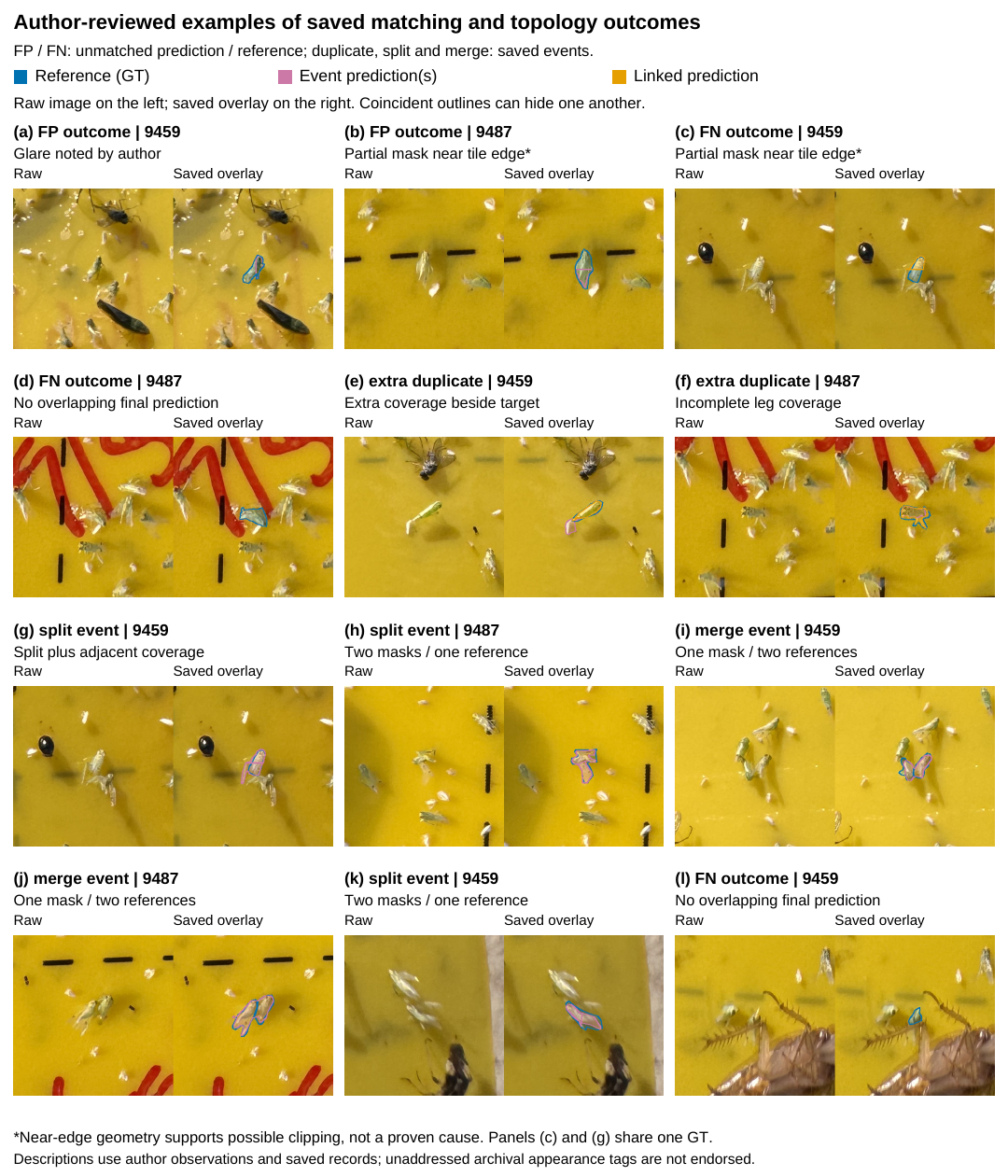}
\caption{Author-reviewed gallery of saved matching and topology events from the non-independent polygon revision subset; score threshold, bounding-box NMS IoU and mask-match IoU are each 0.5. Each panel pairs an unchanged raw crop with its saved overlay. Blue denotes reference masks, magenta event prediction(s), and orange a linked prediction (best-overlap in c; matched representative in e,f). Coincident outlines can obscure one another. Panels d,l show only the reference: no retained final prediction has positive mask overlap in those records. FP is an unmatched prediction, not necessarily a non-CJ organism. Duplication (e,f), splitting (g,h,k) and merging (i,j) retain their saved definitions; c and g share one reference insect. The panel descriptions are based on the first author's qualitative visual review; appearance tags not assessed by the author are not treated as confirmed findings. These 12 selected records illustrate errors, not independent insects, causal mechanisms or population frequencies.}
\label{fig:failure_case_gallery}
\end{figure*}

\subsection{Active learning behaviour and label-efficiency}

Figure 10 summarises 122 saved best-per-round records, with incomplete-input rounds identified separately and no cumulative-best envelope. The heterogeneous historical trajectory is diagnostic; it is not a controlled learning curve or evidence of training-only checkpoint selection.

Figure 11 uses a separate historical plotting route. It orders 93 features, replaces non-finite or missing inputs with zero, and computes r92 probabilities. Under this preparation, 98 of 10,196 candidates satisfy $|p-0.50|\leq0.20$. The supplied full score vector was generated by fixed-model replay, not recovered as an original row-level log. These scores differ from both the inherited \texttt{xgb\_proba} column and the fitted-imputation scores used for the principal candidate metrics. The selected cases are not an operational Top-50 batch.

Figure 12 provides an illustrative view of candidates in the saved PCA projection alongside archived similarity and classifier probability. The two-dimensional projection need not maximise class separation. Its historical fitting population and a common raw-cosine convention remain unverified. The plotted associations are therefore diagnostic, not controlled estimates of feature effects.

\linelabel{jr10:results:start}In the separate offline simulation, the 100-label random arm has AP 0.937 $\pm$ 0.013 and the uncertainty arm 0.926 $\pm$ 0.024. Both are initialisation results, obtained before policy-specific acquisition from different random samples. At every later tabulated budget of 200--2,000 labels, uncertainty has higher mean AP; the full curve also shows this ordering at 150. The spread is sample SD across ten repeats on one holdout, not an independent-card confidence interval. These trajectories depend on the fixed, previously processed and scored input. They do not measure total supervision, prospective reviewer behaviour, changing proposal pools, or annotation-time savings.\linelabel{jr10:results:end}

\begin{figure}[!htbp]
\centering
\includegraphics[width=0.85\linewidth]{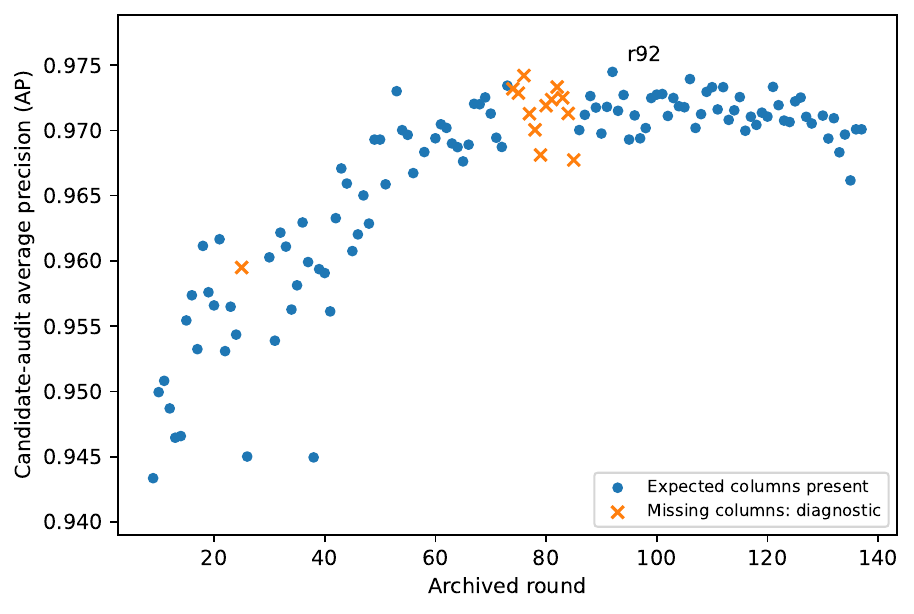}
\caption{Historical candidate-audit AP for the 122 retained best-per-round records, regenerated from their saved table. Crosses separately identify input-incomplete rounds r74--r85 (13 absent GV columns) and r25 (872 absent columns); circles indicate that expected column names are present, not that all values were measured. No cumulative-best envelope or pooled uncertainty band is shown. This heterogeneous trajectory is a diagnostic historical record, not a controlled learning curve or independent evidence of active-learning gains.}
\label{fig:learning_curve}
\end{figure}

\begin{figure}[!htbp]
\centering
\includegraphics[width=0.85\linewidth]{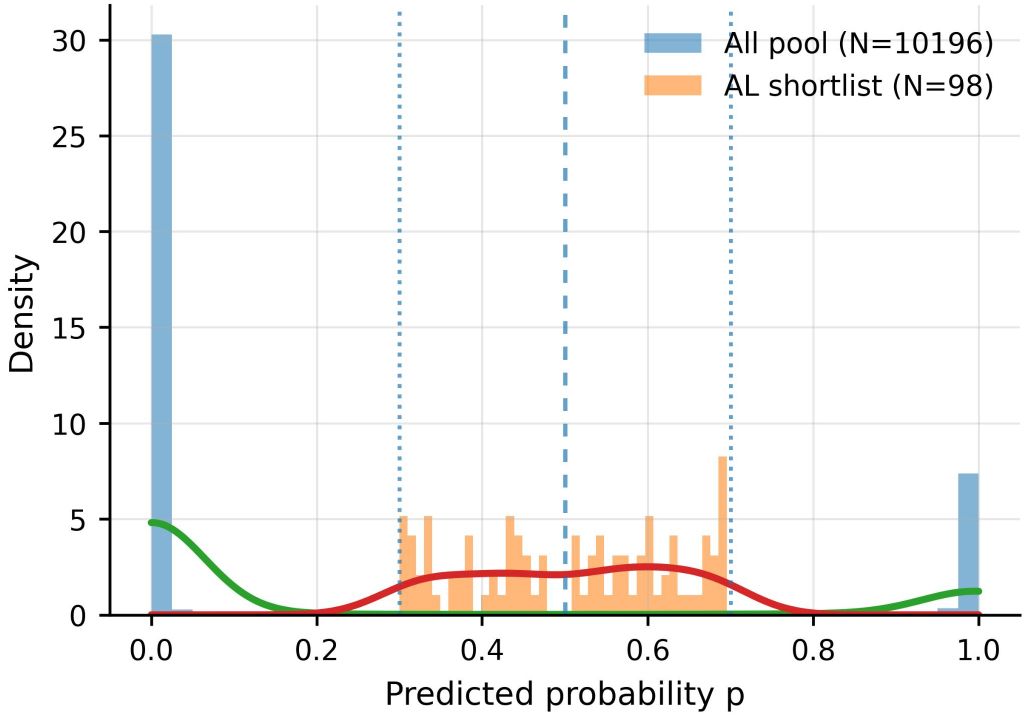}
\caption{``Where \AL\ looks'': figure-specific r92 probabilities for 10{,}196 candidates and 98 margin-selected cases. Missing inputs are zero-filled for this historical plotting route; these are not the canonical metric scores or an operational Top-50 batch.}
\label{fig:where_al_looks}
\end{figure}

\begin{figure}[!htbp]
\centering
\includegraphics[width=0.95\linewidth]{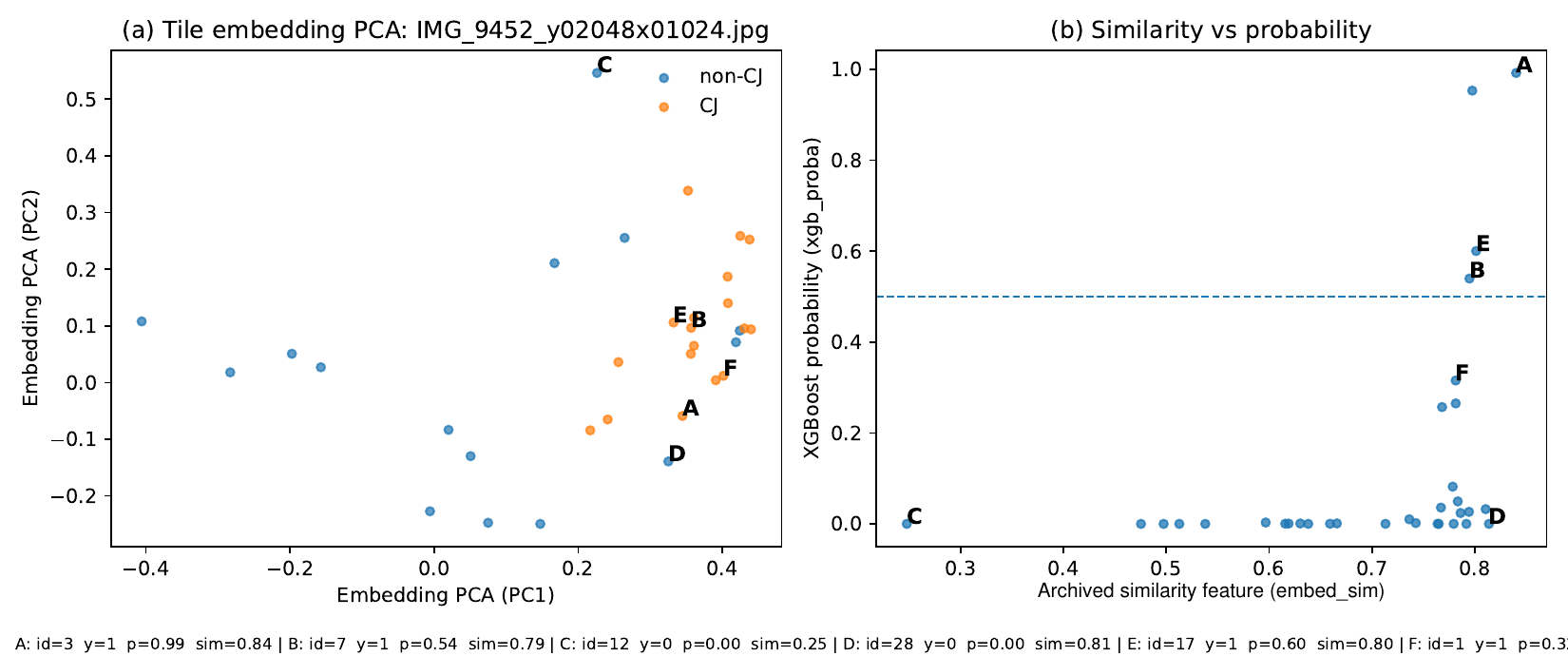}
\caption{Example tile-level embedding PCA and prototype similarity diagnostics. Candidates are displayed in two coordinates of the saved PCA projection; points are annotated to highlight selected review examples. The historical component-fitting population and its binding to r92 are not established by this visualisation. The archived similarity scalar is plotted against the archived classifier probability. This illustration does not establish a common raw-cosine convention or the score-generation identity of every plotted record.}
\label{fig:pca_tile_example}
\end{figure}

\begin{figure}[!htbp]
\centering
\includegraphics[width=0.85\linewidth]{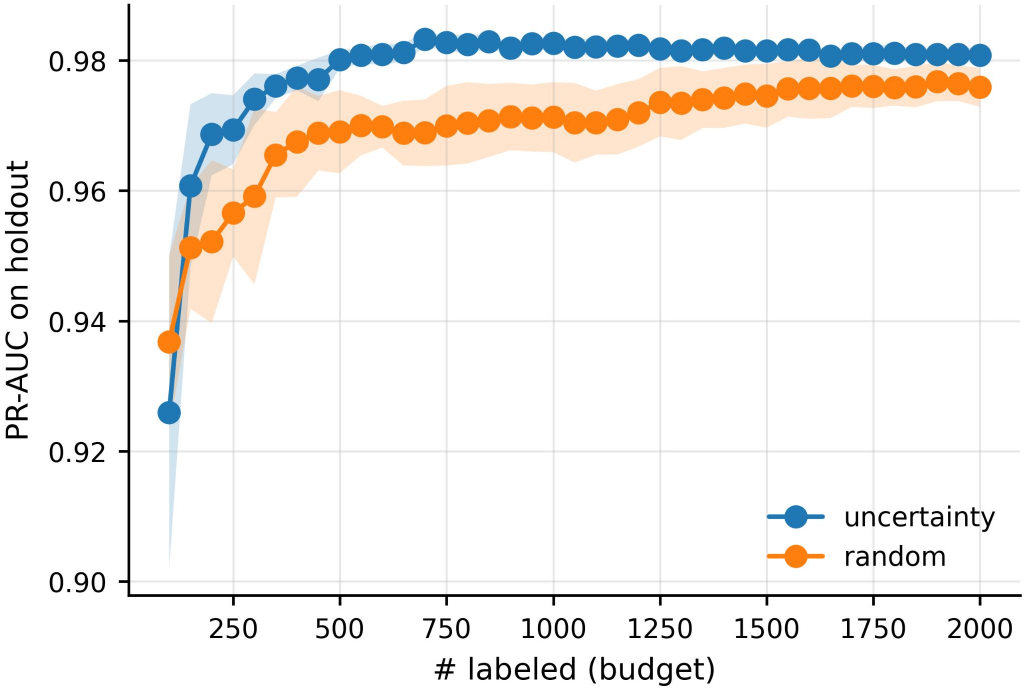}
\caption{Fixed-pool offline oracle trajectories at cumulative candidate-label budgets, including the 100-label initial sample. The plotted label ``PR-AUC'' denotes threshold-free average precision; curves and bands show mean and one sample standard deviation across 10 repeats. Strategy arms have separate initial draws, and the 100-label point precedes policy-specific acquisition. Existing labels/features and one internal holdout are reused; this is not a prospective human-review trial.}
\label{fig:al_vs_random}
\end{figure}

\begin{table}[!htbp]
\centering
\small
\caption{Fixed-pool offline oracle comparison: mean $\pm$ sample standard deviation of threshold-free average precision across 10 repeats. Budgets count selected candidate labels, including the initial 100, not cards/images, human minutes or total upstream supervision. The 100-label point is scored before acquisition and the arms have different initial random samples. One fixed internal holdout is reused; repeats are not independent card collections or paired identical-start comparisons.}
\label{tab:al_vs_random}
\begin{tabular}{r c c}
\toprule
Candidate-label budget & Uncertainty arm & Random arm \\
\midrule
100  & $0.926 \pm 0.024$ & $0.937 \pm 0.013$ \\
200  & $0.969 \pm 0.006$ & $0.952 \pm 0.012$ \\
300  & $0.974 \pm 0.004$ & $0.959 \pm 0.014$ \\
500  & $0.980 \pm 0.001$ & $0.969 \pm 0.006$ \\
1000 & $0.983 \pm 0.001$ & $0.971 \pm 0.005$ \\
2000 & $0.981 \pm 0.001$ & $0.976 \pm 0.003$ \\
\bottomrule
\end{tabular}

\vspace{3pt}
\footnotesize
% (source CSVs are listed once in availability.tex)
\end{table}

\subsection{Bounded engineering runtime and resource profile}

\label{sec:runtime_results}

\linelabel{jr07:results:start}The measured route took 2,418.56 s on its first-process pass and a median of 1,977.72 s, or 32.96 min, across three warm passes. Warm times ranged from 1,973.77 to 1,990.74 s (Table 10). The reciprocal, 1.82 cards/h, is a conversion of the one-card time rather than observed multi-card throughput. Each pass produced 2,111 candidates: 1,762 automatic and 349 prompted. These counts describe the workload, not prediction quality.\linelabel{jr07:results:end}

Proposal generation, including ancillary YOLO prompting, dominates the time. The CPU r92 adapter and prediction loop takes a warm median of 2.062 s, excluding input-table assembly and final writing.

\linelabel{jr07:separate:start}Historical r92 fit duration and interface latency remain unavailable. A separate Full-ablation record reports 5.608 s for CUDA training plus post-fit saving, reload/parity, validation, and prediction round-trip checks. It excludes earlier preparation and resampling, so it is neither isolated fit time nor total study cost and is not combined with AM01. The associated 1,626-MiB observation does not record whether sampling was process-specific or device-wide. AM01 also contains a reserved-memory counter above device capacity whose physical interpretation is unresolved; it remains in the technical record rather than being presented as required VRAM. No matched-baseline, scaling, or interface-latency comparison was performed.\linelabel{jr07:separate:end}

\begin{table*}[t]
\centering
\footnotesize
\setlength{\tabcolsep}{4pt}
\renewcommand{\arraystretch}{1.12}
\caption{Recorded operational profile of one $3024\times4032$-pixel card: 48 tiles and 2{,}111 candidates per pass. Times are seconds per this card; warm values are the median and observed range of three same-process repetitions, not confidence intervals. The first pass excludes the separate 7.026-s initialisation and is not a controlled cold start. The direct outer total includes the component intervals and scored-CSV writing; it must not be added to them. The profiled ancillary-YOLO/multiscale route uses a 74-field adapter into the 93-predictor model, not the scientific audit's input contract. PyTorch values are process-level allocated counters observed during the named stage (identical across warm passes); GPU-wide and RSS maxima are sampled. These memory quantities are separate, non-additive observations, not minimum hardware requirements.}
\label{tab:runtime_profile}
\begin{tabularx}{\textwidth}{@{}>{\raggedright\arraybackslash}p{0.46\textwidth} >{\centering\arraybackslash}p{0.15\textwidth} >{\centering\arraybackslash}X@{}}
\toprule
\textbf{Measurement and scope} & \textbf{First process} & \textbf{Warm median [min, max]} \\
\midrule
Preprocessing, warping and tiling; CPU (s/card) & 2.763 & 2.792 [2.770, 2.822] \\
SAM2 proposals plus ancillary YOLO; CUDA (s/card) & 2{,}385.12 & 1{,}943.48 [1{,}940.03, 1{,}957.32] \\
Handcrafted features; CPU (s/card) & 12.585 & 12.598 [12.458, 12.654] \\
ResNet embedding extraction; CUDA (s/card) & 14.984 & 15.419 [14.981, 15.614] \\
Frozen PCA transformation; CPU (s/card) & 0.026438 & 0.017527 [0.017453, 0.031166] \\
Candidate-table assembly and durable write; CPU (s/card) & 0.734 & 0.862 [0.730, 0.869] \\
r92 adapter and prediction loop; CPU (s/card) & 2.110 & 2.062 [2.041, 2.172] \\
Direct image-to-scored-table total (s/card) & 2{,}418.56 & 1{,}977.72 [1{,}973.77, 1{,}990.74] \\
\midrule
Proposal-stage PyTorch peak allocated memory (MiB) & 19{,}439.4 & 19{,}439.4 \\
Embedding-stage PyTorch peak allocated memory (MiB) & 1{,}145.5 & 1{,}145.5 \\
Pass-level sampled device-wide GPU peak (MiB) & 24{,}060 & 24{,}019 [24{,}019, 24{,}031] \\
Pass-level sampled process-RSS peak (GiB) & 3.530 & 3.601 [3.587, 3.621] \\
\bottomrule
\end{tabularx}
\renewcommand{\arraystretch}{1.0}
\end{table*}

\section{Discussion}

\subsection{Summary of main findings and practical significance}

Preparing training data remains a practical challenge for sticky-trap monitoring, particularly where images contain dense clutter, reflections, and adhesive artefacts \cite{teixeira2023review,li2022spectral,checola2024dataset}. This study addresses that challenge by connecting proposed instances with classifier scores and recorded human decisions. Its value lies in making those steps inspectable and evaluating their outputs separately.

The first-author pilot recorded lower interaction-gap estimates for CJ/non-CJ candidate review than for CJ-only bounding-box job activity. However, the 74.0--90.3\% differences concern unequal tasks, not equivalent final outputs. Table 4 identifies the excluded operations and the distinction between timed review and quality assessment.

Within the retrospective candidate audit, r92 achieved AP 0.9745 and F1 0.9323. It had the highest AP among the seven checkpoints with expected input columns available, whereas r112 had the highest fixed-threshold F1. These results describe classification of the archived candidates, including those carrying the \texttt{border-or-tiny} flag. That flag is not a measured fragmentation label, and the results do not establish performance in other acquisition domains.

The point and polygon audits answer questions that candidate classification alone cannot resolve. Point coverage separates proposal misses from downstream rejection. Polygon matching measures automated instance precision and recall, topology events, and overlap among matched masks. Together they provide a more useful description of the workflow than a single accuracy value. Preparing reviewed COCO-style instances for downstream training remains an intended application; models trained on those exports were not evaluated here.

\subsection{Relation to prior work on sticky-trap monitoring}

\linelabel{revloc:17:start}Our contribution is an inspectable route from segmentation proposals to target-specific review and training-data preparation. The segmentation, feature, and classifier methods are established. Rather than introducing another detector architecture, the study records how these components are used together in one sticky-card setting and measures candidate discrimination, proposal and instance outcomes, pilot human effort, and fixed-pool acquisition behaviour.\linelabel{revloc:17:end}

These measurements describe the stages without establishing a general cost or accuracy advantage caused by their integration. The same records could support later maintenance of trap readers, but updated annotations and downstream models would still need independent assessment, particularly after acquisition conditions change.

Sparse-label approaches provide another option. Ciampi and colleagues, for example, use dot annotations for whitefly abundance estimation \cite{ciampi2023dot}. Our workflow instead retains proposed instance geometry while shifting part of the human task from drawing to accept/flip decisions and recorded corrections. The approaches need not be mutually exclusive: dots, boxes, or sparse clicks could provide initial information for later mask preparation. Comparing their efficiency requires matched tasks and independently assessed final outputs.

\subsection{Why foundation segmentation models are useful for dataset construction in agriculture}

The workflow uses a foundation segmenter to propose many possible instances, then applies target-specific classification and human review. This separation allows proposal noise to be examined before labels are accepted. It does not remove the need to assess the accepted labels independently, and the present performance evidence remains limited to the reported acquisition setting.

Trap colour, lighting, and capture devices can affect recognition \cite{ong2024trapcolor}. Background-referenced colour features, preprocessing, and review logs provide ways to inspect related errors. However, we did not test whether these choices detect drift or maintain performance across trap batches, seasons, or devices. Such benefits require direct evaluation rather than inference from the presence of logging.

\subsection{Active learning behaviour and label-efficiency}

The offline trajectories favour uncertainty sampling after the initial budget, but the design limits what can be concluded. At 100 labels, the models have not yet used either acquisition policy and start from different random samples. That difference does not diagnose outlier selection or identify a switching budget for a deployed system.

\linelabel{revloc:25:start}The later results support further testing of uncertainty-based selection on this task. A prospective comparison should control initial samples and measure human effort separately. The present experiment reuses one reviewed pool and holdout, assumes existing labels are correct, and does not simulate changing proposals, feature states, acquisition conditions, or reviewer behaviour. Its retained input also includes a score-derived uncertainty feature. The budgets therefore measure selected labels within that processed table, not total annotation cost or learning without prior supervision.\linelabel{revloc:25:end}

\subsection{Interpretability, debugging, and operational trade-offs}

Explicit geometry, colour, texture, embedding, and diagnostic fields help connect candidate errors with their recorded representation. This supports inspection of fragments, glare, or ink-related examples. Whether changing acquisition, proposals, review policy, or training data improves those outcomes must be tested separately.

\linelabel{jr05:interpretation:start}The ablation identifies sensitivity under one fixed preparation. Colour removal has the largest observed effect among engineered-family removals, while shape removal has a smaller AP-specific effect. Weak deep-only performance does not show that adding deep features improves the manual subset. The manual-versus-Full intervals include zero for AP, recall, and F1, establishing neither an incremental benefit nor equivalence. Shared full-space resampling and removal of dependent composites further limit causal interpretation of individual families. Small recall decreases after removing weights or Safe-SMOTE do not establish corresponding AP or F1 gains.\linelabel{jr05:interpretation:end}

\linelabel{jr05:rationale:start}XGBoost was chosen to combine heterogeneous stored descriptors and accommodate review-dependent weights. SAM2 and ResNet already provide deep-learning components. This explains the design, but does not rank classifier families or isolate the contribution of SAM2 or the complete review-and-retrain cycle.\linelabel{jr05:rationale:end}

\linelabel{jr08:interpretation:start}The gallery connects saved outcomes to image examples. Author observations describe incomplete masks, neighbouring-object inclusion, omitted appendages, and split/merge geometry. Possible clipping is consistent with the recorded tile edges, but has not been tested as a cause. The panel descriptions reflect the first author's qualitative visual observations. These examples can guide targeted checks; they do not measure appearance prevalence, independent-expert agreement, or the effectiveness of a remedy.\linelabel{jr08:interpretation:end}

Finally, a large proposal pool does not translate directly into measured review time. The pilot does not explain between-card timing differences or quantify the effect of changing a threshold. Studies of proposal volume, deduplication, and uncertainty selection should hold the task fixed and assess final quality independently.

\subsection{Limitations and future directions}

\linelabel{revloc:02:start}The main limitations concern evaluation scope, historical records, human effort, and transfer beyond the acquisition setting.\linelabel{revloc:02:end}

\linelabel{jr02:limits:start}The training export and audit do not share an identical feature representation. Eight audit gates are median-imputed, spatial encoding differs, and the similarity and transform states are not fully linked across stages. Reproducing saved probabilities verifies that scoring calculation, not a uniform raw-image pipeline. Any corrected image-to-feature implementation should be evaluated as a new model/data version rather than silently substituted into historical inputs.\linelabel{jr02:limits:end}

\linelabel{jr11:quality_limits:start}Candidate metrics omit insects without proposals. The point audit makes the downstream limitation clear: 118 of 740 insects are missed at 0.50, although only three lack a covering proposal. The polygon audit adds false-positive, duplicate, split/merge, and matched-overlap measurements, but uses only three cards and shares IMG\_9487 with the candidate audit. The point audit also shares IMG\_9406. The gallery comes from the same polygon subset and contains 12 selected event records reviewed qualitatively by the first author. Neither these examples nor matched-only IoU/Dice describe complete final-dataset quality. Larger, card-disjoint and acquisition-diverse polygon evaluation is needed, followed by independent testing of downstream models trained on reviewed instances.\linelabel{jr11:quality_limits:end}

Historical proposal origin is incomplete. Saved YOLO-support fields and prompted masks prevent an AMG-only description of the entire pool. The scientific evaluators use XGBoost probabilities, but do not isolate the contribution of external prompting. That question requires a controlled proposal-policy comparison.

\linelabel{jr03:limits:start}Recovered records identify data populations without reconstructing the full training history. The 84-card snapshot contains the saved internal-test records, while the 128-image registry and 127-ID list describe an earlier stage rather than a complete annotation census. The count of 129 remains unconfirmed. Original inner folds and a pre-audit r92 selection decision were not recovered. The 134-model ranking and ten-checkpoint rescoring remain retrospective, and revision controls do not remove that earlier audit exposure. Similarly, reproducing a PCA mean and prototype does not identify the component fit or transforms used by r92. Six reference-collection cards occur in its saved internal-test set, but the missing row-level linkage prevents conclusions about either training-only preprocessing or the size of an effective leakage contribution.\linelabel{jr03:limits:end}

\linelabel{jr06:limits:start}The effort study compares different tasks on three cards with one annotator. Its logs reproduce the selected estimates but do not measure all search, correction, preparation, or bulk-handling costs. Review uses 0.40, whereas automated-mask validation uses 0.50 and does not assess the timed final exports. The alternate IMG\_9486 session and the absence of a prospective session-selection rule are also retained. A matched final-mask study with explicit human and machine timing, multiple annotators, and independent quality assessment remains necessary.\linelabel{jr06:limits:end}

\linelabel{jr11:domain_limits:start}The application domain is narrow: one target pest, one described yellow-card type, two nearby fields, one imaging campaign, and one camera protocol. The first author's account supports 18 imaging days and one photograph per physical card, not a complete daily field ledger or common exposure period. These facts do not establish independence among trap locations. Transfer to other taxa, crops, regions, seasons, traps, adhesives, cameras, or lighting conditions is untested. Future evaluation should report results by acquisition condition and compare handheld capture with a standardised fixed rig.\linelabel{jr11:domain_limits:end}

\linelabel{jr07:limits:start}The operational profile measures 32.96 min per card at the warm median for its defined route, predominantly in proposal generation. It neither establishes an advantage over another method nor covers the full curation process. Its feature adapter, settings, hardware, batching, input density, and cache state limit transfer of the timing. Historical r92 retraining, interface latency, and matched-baseline throughput remain unmeasured. The separate human-effort pilot cannot be added to this profile to obtain a full-workflow total.\linelabel{jr07:limits:end}

Deployment through lightweight models \cite{kargar2025tiny} or repeated-image smart traps \cite{geissmann2022sticky} remains a possible extension. Comparative throughput, resource cost, and downstream quality must be measured before claiming operational-scale benefits.

\linelabel{jr05:limits:start}The ablation also remains conditional on one preparation and fitted realisation. Prediction-only bootstrap intervals do not measure training-seed variability, adjust for multiple comparisons, or establish equivalence. Shared full-space augmentation and fixed audit harmonisation differ from independently rebuilt reduced-feature pipelines. The exploratory PCA-column removal is not a true no-PCA test, and no alternative classifier-family or end-to-end module comparison was performed.\linelabel{jr05:limits:end}

These limits define the present contribution: a documented connection between proposed instances and recorded review, with measured outcomes for specified parts of the workflow. Its effects on annotation cost and downstream performance require further evaluation.

\section{Conclusions}

\linelabel{revloc:03:start}This study presents a candidate-first workflow for preparing sticky-trap training data. Proposed masks, target-class scores, and recorded human decisions are connected through traceable instance records. The contribution is the organisation and separate evaluation of those stages, rather than a new detection architecture.\linelabel{revloc:03:end}

\linelabel{jr11:conclusion_quality:start}In the retrospective ten-card audit, r92 achieved AP 0.9745 and F1 0.9323 at 0.50. The calculation uses archived features, including eight median-imputed gates, and does not establish independent checkpoint selection or a common historical image-to-feature generator. The point audit separates 737/740 proposal coverage from 622/740 final coverage, with 115 of 118 misses occurring downstream. The three-card polygon audit measures automated output before correction: precision 0.862, recall 0.825, F1 0.843, and mean IoU/Dice of 0.747/0.852 over 343 matches. Its small, overlapping population and matched-only overlap measures do not establish complete final-dataset quality.\linelabel{jr11:conclusion_quality:end}

\linelabel{jr11:conclusion_components:start}The controlled ablation shows sensitivity to colour removal, but no clear gain from the combined representation over the manual-feature subset. It does not establish equivalence, compare classifier families, or replace the unperformed true no-PCA experiment. The separate offline simulation favours uncertainty sampling at the tabulated 200--2,000-label budgets, but its processed input and different initial samples limit interpretation as prospective learning evidence.\linelabel{jr11:conclusion_components:end}

\linelabel{jr11:conclusion_effort:start}The first-author pilot records lower log-based time for candidate review than for bounding-box job activity. Because the tasks, outputs, and timing exclusions differ, the 74.0--90.3\% differences are not general or equal-quality time-saving estimates. The runtime profile is similarly confined to its measured image-to-scored-table route.\linelabel{jr11:conclusion_effort:end}

\linelabel{jr11:conclusion_future:start}Further evaluation should use independent cards from varied acquisition conditions, matched final-mask tasks with multiple annotators, and downstream models trained on reviewed instances. Those tests would assess the practical benefits for which the workflow was designed.\linelabel{jr11:conclusion_future:end}

\section*{Funding}
This research did not receive any specific grant from funding agencies in the public, commercial, or not-for-profit sectors.

\section*{Declaration of competing interest}
The authors declare that they have no known competing financial interests or personal relationships that could have appeared to influence the work reported in this paper.

% JR11: factual pre-deployment working text. JR09 access verification remains OPEN.
\section*{Data availability}
\linelabel{revloc:30:start}The study-evidence package is designated for confidential review through Zenodo, separately from the public software and examples. It includes candidate and feature tables, available checkpoints, annotations, prediction geometry, review logs, and reproduction instructions. The supplied extraction summary records presence and hash checks for 84 training-review histories and nine additional candidate-checkpoint derivatives, distinct from the ablation models.

A confidential preview link has been supplied separately.\linelabel{revloc:30:end}

\section*{Code availability}
\linelabel{revloc:29:start}The author-designated repositories are \url{https://github.com/UGA-AgRobotics/compag-curation} for the study companion and \url{https://github.com/UGA-AgRobotics/compag-annotator} for the separate general-purpose annotation application. The supplied Annotator documentation identifies version 1.0.0rc24.
\linelabel{revloc:29:end}

\begin{samepage}
\section*{CRediT author contributions}

Hasan Jahanifar: Conceptualization, Methodology, Formal analysis, Data curation, Visualization, Writing -- original draft.

Hasan Mirzakhaninafchi: Methodology, Validation, Writing -- review \& editing.

Wesley M. Porter: Supervision, Resources, Funding acquisition, Project administration, Writing -- review \& editing.

Denis O. Kiobia: Investigation, Data curation, Writing -- review \& editing.

Glen C. Rains: Conceptualization, Supervision, Writing -- review \& editing.
\end{samepage}

% ---------------------------------------------------------------------
% Supplementary material (optional in compiled PDF)
% ---------------------------------------------------------------------
\newif\ifwithsupplementary
\withsupplementarytrue % set to \withsupplementarytrue to include Supplementary Table S1 in the compiled PDF

\ifwithsupplementary
\clearpage

\begingroup
\setcounter{table}{0}
\renewcommand{\thetable}{S\arabic{table}}
\setcounter{figure}{0}
\renewcommand{\thefigure}{S\arabic{figure}}

% local formatting for wide supplementary tables in 2-column layout
\setlength{\tabcolsep}{4pt}
\renewcommand{\arraystretch}{0.95}

% ---------------------------------------------------------------------
% Table S1 (Part A)
% ---------------------------------------------------------------------
\begin{table*}[!t]
\centering
{\Large\bfseries Supplementary material\par}\vspace{0.5em}
\scriptsize
\caption{Workflow settings and their evidence scope. Part E distinguishes recorded r92 settings from options available in the recovered trainer. A configuration value does not establish that a particular historical branch was executed. Tables S6 and S7 describe the remaining training and preprocessing limits. YOLO settings identify implementation options; the scientific evaluators use XGBoost scores, while the origin of some historical proposals remains unverified.}
\label{tab:supp_config_repro}
\begin{tabularx}{\textwidth}{@{}>{\raggedright\arraybackslash}p{0.31\textwidth}>{\raggedright\arraybackslash}X@{}}
\toprule
\textbf{Component / parameter} & \textbf{Value} \\
\midrule
\multicolumn{2}{@{}l}{\textbf{(A) Preprocessing (warp + dashed-grid localisation)}} \\
\midrule
Card warp (HSV segmentation) &
HSV lower = [15, 40, 60], upper = [40, 255, 255]; largest connected component; quadrilateral via \texttt{approxPolyDP} with $\epsilon=0.02\times$ perimeter; fallback = identity warp if quadrilateral not found. \\

Grid lines expected count &
Horizontal lines = 5, vertical lines = 3. \\

Darkness map (grid) &
$\sigma_{\mathrm{bg}}=\max(10,\;0.02\times \min(H,W))$; threshold $T=\mathrm{clip}(\mathrm{percentile}(dark,\;p),\;10,80)$. \\

Robust sweep (grid) &
$p$ sweep list = \{92, 90, 88, 85, 82, 80\}; border mask fraction sweep = \{0.05, 0.04, 0.03, 0.02\}. \\

Projection/peak search (grid) &
Gaussian smoothing $\sigma=6$; peak search radius = 28 px; minimum peak separation = 6 px. \\

Spacing constraints (grid) &
Expected spacing ratios calibrated on a reference warp; tolerance fraction = 0.15 (both axes). \\

Grid acceptance threshold &
Minimum mean normalised peak score: horizontal = 0.10, vertical = 0.10. \\
\bottomrule
\end{tabularx}
\end{table*}

% ---------------------------------------------------------------------
% Table S1 (Part B)
% ---------------------------------------------------------------------
\begin{table*}[!t]
\ContinuedFloat
\centering
\scriptsize
\caption{Reproducibility configuration summary (continued).}
\begin{tabularx}{\textwidth}{@{}>{\raggedright\arraybackslash}p{0.31\textwidth}>{\raggedright\arraybackslash}X@{}}
\toprule
\textbf{Component / parameter} & \textbf{Value} \\
\midrule
\multicolumn{2}{@{}l}{\textbf{(B) Tiling}} \\
\midrule
Tile size &
$512\times512$ px. \\

Tile stride / overlap &
The main grid uses a stride of 512 pixels from the image origin. The last tile on each axis is anchored to the far edge to cover the full image, which can introduce limited boundary overlap. Where padding is needed, missing pixels receive the constant value of the crop's bottom-right pixel. \\

Tile naming (bookkeeping) &
\texttt{<base>\_y<yyyyy>x<xxxxx>.jpg} (top-left coordinates in the original image; zero-padded). \\
\midrule
\multicolumn{2}{@{}l}{\textbf{(C) \SAM\ proposals (prompt + AMG)}} \\
\midrule
\SAM\ variant / weights &
Run-time parameters. Configuration used in runner: \texttt{configs/sam2.1/sam2.1\_hiera\_l.yaml} + \texttt{sam2.1\_hiera\_large.pt}. \\

Proposal policy &
The documented policy is \texttt{sam2\_policy=both}, combining AMG with optional box prompts. Saved prompted masks are available, but the complete historical prompt/AMG inventory is not established. \\

AMG parameters (recall-oriented) &
\texttt{points\_per\_side}=64; \texttt{points\_per\_batch}=512; \texttt{pred\_iou\_thresh}=0.80; \texttt{stability\_score\_thresh}=0.88; \texttt{crop\_n\_layers}=0; \texttt{crop\_n\_points\_downscale\_factor}=2; \texttt{crop\_overlap\_ratio}=0.40. \\

Largest-mask handling &
\texttt{exclude\_largest}=\texttt{false} (\texttt{--no-exclude-largest}). \\

Multi-scale AMG (optional) &
\texttt{ms\_scales}=\{1.0\} (single scale); merge IoU threshold \texttt{ms\_merge\_iou}=0.75; cap \texttt{ms\_max\_masks}=500 total masks per tile (post-merge). \\

Gate prefilter (optional) &
Gate indicators recorded (see (D)). With \texttt{use\_xgb\_inference=true}, gates are logged for analysis and not used to suppress proposals. \\
\bottomrule
\end{tabularx}
\end{table*}

% ---------------------------------------------------------------------
% Table S1 (Part D)
% ---------------------------------------------------------------------
\begin{table*}[!t]
\ContinuedFloat
\centering
\scriptsize
\caption{Reproducibility configuration summary (continued).}
\begin{tabularx}{\textwidth}{@{}>{\raggedright\arraybackslash}p{0.31\textwidth}>{\raggedright\arraybackslash}X@{}}
\toprule
\textbf{Component / parameter} & \textbf{Value} \\
\midrule
\multicolumn{2}{@{}l}{\textbf{(D) Features}} \\
\midrule
Feature set mode &
The \texttt{ultra} exporter produces the feature table. The retained r92 model uses 93 ordered inputs. Training contains seven continuous gate scores and one binary gate; all eight audit gate columns are empty and replaced with fitted medians (Table S8). \\

Embedding backbone &
ImageNet-pretrained \texttt{resnet50} (torchvision); \texttt{fc} replaced by identity. \\

Masked crop padding &
\texttt{PAD\_FRAC}=0.10. \\

Masked crop multi-scale (feature export only) &
The training exporter resizes images and masks at 0.67, 0.80, 1.00, and 1.25 before cropping and feature extraction. The separate recovered prototype/PCA recipe crops first and then uses patch scales of 0.85, 1.00, and 1.15. \\

Prototype similarity &
The recovered training exporter stores $\operatorname{clip}((z^\top\mu+1)/2,0,1)$. The audit retains its archived scalar without conversion. A common raw-embedding and transform state has not been verified (Table S7). \\

PCA projection &
The \texttt{ultra} route loads 32 components from an \texttt{.npz} file. The historical data-addition routine can update the transform, so one unchanged state across all rounds is not established. Archived r92 rescoring retains the saved feature values; the controlled ablation uses the fixed transformations described in Section 2.8. Table S7 describes the missing component-fit and row-level linkage. \\
\bottomrule
\end{tabularx}
\end{table*}

% ---------------------------------------------------------------------
% Table S1 (Part E)
% ---------------------------------------------------------------------
\begin{table*}[!t]
\ContinuedFloat
\centering
\scriptsize
\caption{Reproducibility configuration summary (continued).}
\begin{tabularx}{\textwidth}{@{}>{\raggedright\arraybackslash}p{0.31\textwidth}>{\raggedright\arraybackslash}X@{}}
\toprule
\textbf{Component / parameter} & \textbf{Value} \\
\midrule
\multicolumn{2}{@{}l}{\textbf{(E) \xgb\ (tabular classifier: training + inference)}} \\
\midrule
Objective / metric &
Binary logistic objective; XGBoost training used \texttt{eval\_metric=aucpr}; manuscript audit results report AP computed with \texttt{average\_precision\_score}. \\

Recovered training configuration &
The r92 records specify a target of five CV splits, 30 early-stopping rounds, and a group-based validation fraction of 0.30. These are settings rather than an executed-fold record. r92 reused previous parameters, and its original inner partitions remain unverified. \\

Hyperparameter search &
The recovered trainer offers 30 sampled configurations with group-aware CV. The r92 sidecars instead record \texttt{param\_source=prev\_best} and no stored CV-best score. A new 30-setting search is not established for r92. \\

Class-imbalance handling &
The recorded configuration combines \texttt{scale\_pos\_weight=1.0}, review-dependent weights, and optional Safe-SMOTE. The code resamples the relevant training subset when feasible, but the exact historical execution is unverified. The separate Full ablation records its shared resampling realisation and leaves validation rows unchanged. \\

Safe-SMOTE search space &
Optional trainer search: \texttt{smote\_\_sampling\_strategy} $\in\{0.4,0.5,0.6\}$ and \texttt{smote\_\_k\_neighbors} $\in\{2,\dots,5\}$. Recorded r92 parameters: ratio 0.5 and three neighbours. The helper skips invalid or unnecessary resampling. \\

Inference toggle &
\texttt{use\_xgb\_inference}=\texttt{true}; base \xgb{} threshold $\tau_{\mathrm{xgb}}=0.50$. \\
\bottomrule
\end{tabularx}
\end{table*}

% ---------------------------------------------------------------------
% Table S1 (Part F+G)
% ---------------------------------------------------------------------
\begin{table*}[!t]
\ContinuedFloat
\centering
\scriptsize
\caption{Reproducibility configuration summary (continued).}
\begin{tabularx}{\textwidth}{@{}>{\raggedright\arraybackslash}p{0.31\textwidth}>{\raggedright\arraybackslash}X@{}}
\toprule
\textbf{Component / parameter} & \textbf{Value} \\
\midrule
\multicolumn{2}{@{}l}{\textbf{(F) Optional \yolo\ support + decision policy}} \\
\midrule
\yolo\ support &
Box prompting and hybrid decisions are implemented, but no controlled performance comparison varies YOLO support. Scientific evaluation uses XGBoost scores; this does not establish that the proposals were generated without YOLO prompts. \\

Optional operational decision settings &
\texttt{det\_policy=hybrid}; $\tau_{\mathrm{det}}=0.50$; \texttt{hybrid\_yolo\_bias} $\beta=0.8$; \texttt{det\_missing=reject}. These are documented operational options, with additional disagreement overrides in the code. They are not the scientific evaluation rule or a verified record of every historical invocation. \\

\yolo\ support thresholds &
Documented optional match criteria: $\tau_{\mathrm{yolo}}=0.20$ (confidence) and $\tau_{\mathrm{iou}}=0.60$ (box IoU). Box prompting uses \texttt{yolo\_pad\_frac}=0.02 and the highest-scoring multimask output. \\

\midrule
\multicolumn{2}{@{}l}{\textbf{(G) \AL\ + human review}} \\
\midrule
Uncertainty criterion &
The five-card archive uses a margin of 0.20 and 50 selected candidates per card, combining review-score uncertainty with XGBoost--YOLO disagreement at the recorded difference threshold of 0.55. \texttt{only\_uncertain=True} operates alongside disagreement selection; it does not confine the entire shortlist to the raw-XGBoost margin. The point-audit margin diagnostic uses raw XGBoost probabilities. \\

Review action $\rightarrow$ training multiplier &
Accept/flip contributes 1.0, uncertain accept/flip 0.4, and skip zero. The trainer can combine other factors before applying this multiplier. The complete historical per-row weight vector is not established. \\
Timed effort pilot (separate setting) & Selected session logs: \texttt{det\_policy=xgb}, $\tau_{\mathrm{xgb}}=0.40$; not the separate automated-mask audit at 0.50. \\

\bottomrule
\end{tabularx}
\end{table*}

% ---------------------------------------------------------------------
% Table S2 — Stratified QC performance slices (border-or-tiny)
% ---------------------------------------------------------------------
\begin{table*}[!t]
\centering
\footnotesize
\setlength{\tabcolsep}{5pt}
\renewcommand{\arraystretch}{1.1}
\caption{Raw r92 performance on the ten-card candidate audit. Confusion counts, precision, recall, and F1 use threshold 0.50; AP uses the complete ranking and \texttt{average\_precision\_score}. The two slices are mutually exclusive and their counts sum to the overall row. Border-or-tiny means contact within four pixels of a tile edge, $\min(w,h)<32$ pixels, or $wh<1500$ pixels$^2$. The flag does not itself identify a fragmented mask.}
\label{tab:supp_stratified_border_tiny}
\begin{tabular}{l r r r r r r r r r}
\toprule
Slice & $n$ & \CJ & TP & FP & FN & AP & Precision & Recall & F1 \\
\midrule
% BEGIN GENERATED TableS2_rows.tex
Border-or-tiny & 8056 & 695 & 644 & 126 & 51 & 0.9320 & 0.8364 & 0.9266 & 0.8792 \\
Non-border/tiny & 2041 & 1337 & 1319 & 90 & 18 & 0.9885 & 0.9361 & 0.9865 & 0.9607 \\
Overall & 10097 & 2032 & 1963 & 216 & 69 & 0.9745 & 0.9009 & 0.9660 & 0.9323 \\
% END GENERATED TableS2_rows.tex
\bottomrule
\end{tabular}
\end{table*}

% ---------------------------------------------------------------------
% Table S3 — Threshold trade-off sweep
% ---------------------------------------------------------------------
\begin{table*}[!t]
\centering
\footnotesize
\setlength{\tabcolsep}{6pt}
\renewcommand{\arraystretch}{1.1}
\caption{Score-threshold sensitivity on the five-card point audit, using the 740 original CVAT points. Coverage is measured after full-image bounding-box NMS at IoU 0.5. Score-eligible candidates are counted before NMS and indicate potential volume, not actual shortlist membership or human time. Table S3 and Figure S1 use the same re-evaluation of saved predictions without new model inference.}
\label{tab:supp_threshold_sweep}
\begin{tabular}{lrrr}
\toprule
$\tau$ & Micro point-coverage recall & Hits/GT & Mean score-eligible candidates/card \\
\midrule
% BEGIN GENERATED TableS3_rows.tex
0.2 & 0.903 & 668/740 & 335.6 \\
0.5 & 0.841 & 622/740 & 302.8 \\
0.8 & 0.745 & 551/740 & 258.2 \\
% END GENERATED TableS3_rows.tex
\bottomrule
\end{tabular}
\end{table*}

% ---------------------------------------------------------------------
% Table S4 — Instance/mask threshold sensitivity
% ---------------------------------------------------------------------
\begin{table*}[!t]
\centering
\scriptsize
\setlength{\tabcolsep}{3.2pt}
\renewcommand{\arraystretch}{1.1}
\caption{Score-threshold sensitivity on the exhaustively polygon-annotated three-card revision subset, with mask-matching IoU fixed at 0.5. ``Pre-NMS/final'' gives the number of score-eligible predictions and the number remaining after full-image NMS. Precision, recall, and F1 are micro-averages. IoU and Dice are means over matched true positives only. Duplicate and merge rates use final predictions as the denominator; split rates use the 416 references. These topology categories can overlap. Prediction counts do not measure review time.}
\label{tab:supp_instance_threshold}
\begin{tabular}{c r r r r r r r r r r}
\toprule
$\tau$ & Pre-NMS/final & TP/FP/FN & Prec. & Rec. & F1 & IoU & Dice & Dup. $n$ (\%) & Split $n$ (\%) & Merge $n$ (\%) \\
\midrule
0.2 & 903/429 & 363/66/53  & 0.846 & 0.873 & 0.859 & 0.744 & 0.850 & 6 (1.4) & 20 (4.8) & 3 (0.7) \\
0.5 & 828/398 & 343/55/73  & 0.862 & 0.825 & 0.843 & 0.747 & 0.852 & 5 (1.3) & 16 (3.8) & 3 (0.8) \\
0.8 & 704/343 & 301/42/115 & 0.878 & 0.724 & 0.793 & 0.748 & 0.853 & 4 (1.2) & 11 (2.6) & 2 (0.6) \\
\bottomrule
\end{tabular}
\end{table*}

% ---------------------------------------------------------------------
% Table S5 — Raw and review-weighted r92 reconciliation
% ---------------------------------------------------------------------
\begin{table*}[!t]
\centering
\footnotesize
\setlength{\tabcolsep}{5pt}
\renewcommand{\arraystretch}{1.1}
\caption{Raw and review-weighted r92 results on the ten-card audit at threshold 0.50. AP is threshold-free. Raw results assign one unit per candidate; weighted results use 1.0 for accept/flip and 0.4 for uncertain accept/flip. Weighted confusion entries are therefore sums of weights rather than integer candidate counts. AP is calculated with \texttt{average\_precision\_score}.}
\label{tab:supp_raw_weighted_r92}
\begin{tabular}{l r r r r r r r r}
\toprule
Mode & TN & FP & FN & TP & AP & Precision & Recall & F1 \\
\midrule
% BEGIN GENERATED TableS5_rows.tex
Raw & 7849 & 216 & 69 & 1963 & 0.9745 & 0.9009 & 0.9660 & 0.9323 \\
Review-weighted & 7848.4 & 216.0 & 68.4 & 1959.4 & 0.9746 & 0.9007 & 0.9663 & 0.9323 \\
% END GENERATED TableS5_rows.tex
\bottomrule
\end{tabular}
\end{table*}

% ---------------------------------------------------------------------

% Table S6 — Recovered data populations and historical binding limits
\begin{table*}[!t]
\centering
\footnotesize
\setlength{\tabcolsep}{5pt}
\renewcommand{\arraystretch}{1.1}
\caption{Recovered data populations and the limits of their connection to historical r92 training. Counts identify source cards and exported rows at different stages; they do not reconstruct the original train/validation/test manifest.}
\label{tab:supp_data_provenance}
\begin{tabularx}{\textwidth}{@{}>{\raggedright\arraybackslash}p{0.25\textwidth} r r >{\raggedright\arraybackslash}X@{}}
\toprule
Population & Cards & Feature/test rows & Evidence and limitation \\
\midrule
Earlier reported source pool & 129 & --- & The historical count is 129, but an authoritative inventory supporting it was not recovered. \\
Recovered source COCO registry & 128 & --- & The registry contains 128 images and 64 annotations, all on IMG\_9316. The other 127 records have no annotations in this file. The associated 127-ID list excludes IMG\_9326. These records identify the difference, not its cause or the complete annotation population. \\
Associated upstream ID list & 127 & --- & The 127 identities match the later feature table. The filename \texttt{orig\_train\_ids.json} does not establish their historical classifier roles. \\
Later feature table & 127 & 511{,}082 & The 84-card snapshot remains unchanged within this table, which adds 43 cards and 147,519 rows. The later table is not substituted for the historical r92 input. \\
Recovered historical feature snapshot & 84 & 363{,}563 & File times are consistent with creation before the saved r92 predictions. All saved test keys and available label, review, and box metadata match, and the retained model reproduces 56,843 probabilities at float32 precision. The exact rows consumed by the original trainer remain unverified. \\
Saved r92 internal-test predictions & 18 & 56{,}843 & Records have identifiable tile, annotation, and scale keys. The 18 cards contribute 72,539 snapshot rows, of which 15,696 are absent from the saved predictions. Original inner folds were not recovered. \\
Reconstructed remaining card population & 66 & 291{,}024 & These 66 cards are the complement of the saved-test card identities within the 84-card snapshot. The complement was reconstructed during revision; it does not establish the original fitting rows, order, or inner folds. \\
\bottomrule
\end{tabularx}
\end{table*}

% Table S7 — PCA/prototype recovery and remaining fit-provenance limits
\begin{table*}[!t]
\centering
\footnotesize
\setlength{\tabcolsep}{5pt}
\renewcommand{\arraystretch}{1.1}
\caption{PCA and prototype evidence recovered during revision. File identity, numerical agreement, and membership consistency provide different kinds of evidence. None supplies the missing link between the historical component fit, transform state, and individual feature rows.}
\label{tab:supp_pca_provenance}
\begin{tabularx}{\textwidth}{@{}>{\raggedright\arraybackslash}p{0.24\textwidth} >{\raggedright\arraybackslash}X@{}}
\toprule
Evidence & Direct result and interpretation \\
\midrule
Saved parameter identities & The recovered laptop and deployment copies are byte-identical. PCA contains a 2,048-dimensional mean and a 32 $\times$ 2,048 component matrix; the prototype contains 2,048 values. These checks identify the parameter files, not the process that fitted them. \\
Raw-array aggregate checks & The float32 mean of the 49,656 $\times$ 2,048 ALL array reproduces the saved PCA mean exactly. Normalising rows of the 6,792 $\times$ 2,048 POS array, averaging in float32, and normalising the mean reproduces the prototype exactly. Maximum absolute errors are zero under the checked arithmetic. These aggregate matches do not identify the component fit or individual vectors. \\
Membership and scale counts & The records cover 633 tiles from 17 cards and 16,552 annotations, including 2,264 CJ instances. Three extraction scales account for the ALL/POS row counts. The records do not assign a crop, annotation, and scale key to each vector. \\
Overlap with saved internal test & IMG\_9322, IMG\_9323, IMG\_9325, IMG\_9329, IMG\_9330, and IMG\_9332 occur in both the reference collection and saved r92 internal-test membership. None overlaps the ten-card audit. Without the exact preprocessing used by r92, this establishes neither training-only preprocessing nor an effective leakage contribution. \\
Distinct parameter states & The near-r92 backup contains parameters different from the older deployment state. Receipts place parameter copying before the update workflow and feature-CSV copying after export. Their proximity in storage and time does not establish that those parameters generated those rows. \\
Raw-to-feature alignment & The raw producer uses scales 0.85, 1.00, and 1.15; the classifier exporter uses 0.67, 0.80, 1.00, and 1.25. The full vector-to-classifier-row mapping is unavailable. True no-PCA remains unperformed; removing exported PCA columns is a different experiment. \\
\bottomrule
\end{tabularx}
\end{table*}

% Table S8 — JR02 verified stage-specific predictor contract
\begin{table*}[!t]
\centering
\footnotesize
\renewcommand{\arraystretch}{1.08}
\caption{The r92 predictor inputs and the differences retained between training and audit. Each audit gate column contains 10,097 missing entries before imputation. The displayed constants are rounded fitted medians; full-precision values, ordered inputs, and replay records are retained separately. These checks verify the saved scoring procedure, not the original feature generator or transform fit.}
\label{tab:supp_feature_contract}
\begin{tabularx}{\textwidth}{@{}p{0.23\textwidth}X X@{}}
\toprule
Item & Recovered training representation & Ten-card audit/scoring representation \\
\midrule
Ordered predictors & Training: 93 inputs, including seven continuous gates and binary \texttt{g\_border}. & Audit: the same ordered names, with 85 populated inputs and eight constant, median-imputed gates. \\
Similarity scalar & Training: the exporter stores $\operatorname{clip}((z^\top\mu+1)/2,0,1)$, repeated in \texttt{g\_embed}. & Audit: saved \texttt{embed\_sim} is unchanged; its connection to a raw-vector convention remains unverified. \\
Spatial context & Training: centroid coordinates are divided by resized tile dimensions and assigned to 3 $\times$ 3 bins. & Audit: saved row and column indices are divided by 4 and 2, with observed maxima of 1.25 and 1.5. This is not the training encoding. \\
Geometry & Training: descriptors use largest-external-contour area and related ratios rather than whole-mask pixel count. & Audit: saved descriptors are retained; rescoring does not regenerate masks or features. \\
SAM confidence / reserved slots & Training confidence fields equal one, and Hu/topology fields are constant. & These fields are excluded from the retained r92 input list. \\
Score reproduction & The retained model reproduces 56,843 saved internal-test probabilities at float32 precision. & It also reproduces 10,097 canonical audit probabilities without refitting. The reported audit operating point remains 0.50. \\
\bottomrule
\end{tabularx}
\vspace{0.6em}
\begin{tabular}{@{}lr lr@{}}
\toprule
Missing gate & Stored imputer constant & Missing gate & Stored imputer constant \\
\midrule
\path{g_border} & 0.000000 & \path{g_color} & 0.116976 \\
\path{g_embed} & 0.816839 & \path{g_light} & 0.507489 \\
\path{g_maha} & 0.894927 & \path{g_quality} & 0.672637 \\
\path{g_robust} & 0.866744 & \path{g_shape} & 0.617214 \\
\bottomrule
\end{tabular}
\end{table*}

% Figure S1 — Threshold trade-off sweep
% ---------------------------------------------------------------------
\begin{figure*}[!t]
\centering
\includegraphics[width=0.78\linewidth]{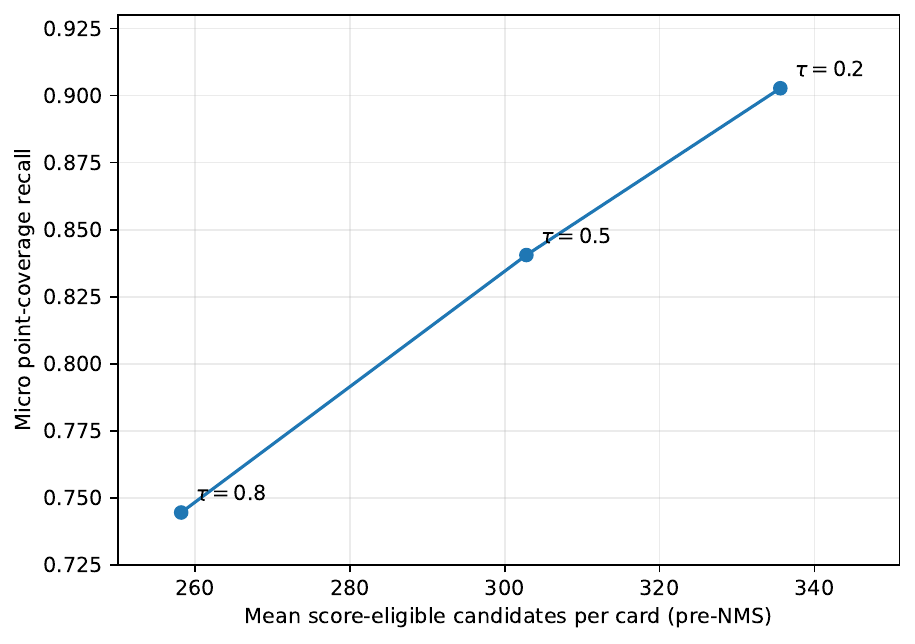}
\caption{Threshold sensitivity from the same re-evaluation as Table S3. Points represent score thresholds 0.2, 0.5, and 0.8; connecting lines are visual guides, not additional evaluated thresholds. Point coverage is measured after NMS, whereas the horizontal count is measured before NMS. That count is not observed reviewer workload. Original predictions and point annotations are unchanged.}
\label{fig:supp_threshold_sweep}
\end{figure*}

\clearpage
\endgroup
\fi

% Ensure the reference list doesn't appear before pending floats
\FloatBarrier

\biboptions{sort&compress}
% Use the locked final bibliography supplied with this submission package.
% This preserves the approved reference list and avoids an unnecessary
% BibTeX step on Overleaf's time-limited free compiler.

\end{document}